\documentclass[11pt]{article}
\usepackage[margin=1in]{geometry}
\usepackage[T1]{fontenc}
\usepackage{lmodern}
\usepackage{amsmath,amssymb,amsthm}
\usepackage{mathtools}
\usepackage{enumitem}
\usepackage{booktabs}
\usepackage{array}
\usepackage{microtype}
\usepackage{needspace}
\usepackage[dvipsnames]{xcolor}
\usepackage[round,authoryear]{natbib}
\usepackage[colorlinks=true,linkcolor=blue!60!black,citecolor=blue!60!black,urlcolor=blue!60!black]{hyperref}
\hypersetup{pdftitle={Optimal-Value Estimation in Linear Bandits: Geometry, Randomization, and Adaptivity},pdfauthor={Amirhossein Meisami}}
\usepackage[capitalise,noabbrev]{cleveref}

\setlist{itemsep=1pt,topsep=3pt}

\newtheorem{theorem}{Theorem}
\newtheorem{lemma}[theorem]{Lemma}
\newtheorem{proposition}[theorem]{Proposition}
\newtheorem{corollary}[theorem]{Corollary}
\theoremstyle{remark}
\newtheorem{remark}[theorem]{Remark}
\newenvironment{keywords}{\par\medskip\noindent\textbf{Keywords:}\ }{\par}

\crefname{theorem}{Theorem}{Theorems}
\crefname{lemma}{Lemma}{Lemmas}
\crefname{proposition}{Proposition}{Propositions}
\crefname{corollary}{Corollary}{Corollaries}
\crefname{remark}{Remark}{Remarks}
\crefname{appendix}{Appendix}{Appendices}

\newcommand{\R}{\mathbb{R}}
\newcommand{\E}{\mathbb{E}}
\renewcommand{\Pr}{\mathbb{P}}
\newcommand{\eps}{\varepsilon}
\newcommand{\cX}{\mathcal{X}}
\newcommand{\cN}{\mathcal{N}}
\newcommand{\TV}{\mathrm{TV}}
\newcommand{\KL}{\mathrm{KL}}
\newcommand{\kl}{\mathrm{kl}}
\newcommand{\cube}{\cX_d}
\newcommand{\Tstar}{T^\star}
\newcommand{\conv}{\mathrm{conv}}

\title{Optimal-Value Estimation in Linear Bandits:\\ Geometry, Randomization, and Adaptivity}
\author{Amirhossein Meisami\\ Independent Researcher\\ \texttt{meisami@umich.edu}}
\date{}

\begin{document}
\maketitle

\begin{abstract}
In a linear bandit with a known action set $\cX\subset\R^d$ and Gaussian noise, how many samples are needed to estimate the optimal value $\max_{x\in\cX}\langle x,\theta\rangle$ to accuracy $\eps$, without finding an optimal action? \citet{mxj} showed that $O(d\log(1/\delta)/\eps^2)$ samples suffice on the Euclidean ball, a factor of $d$ fewer than identifying an $\eps$-optimal action, and asked whether this holds for every action set. It does not. On the hypercube $\{\pm1/\sqrt d\}^d$ the minimax sample complexity at fixed confidence is $\Theta\big(d^2/(\eps^2\log d)\big)$, and so is that of every full-dimensional affine image of the cube, including $\{0,1\}^d$; the saving over identification is a factor of $d$ on the ball, $\log d$ on the cube and a constant on the cross-polytope. Because every vertex of the cube puts weight $1/\sqrt d$ on every coordinate, an adaptive learner learns about any single coordinate no faster than a non-adaptive one, so the moment-matching priors of \citet{cailow} apply; a projection lemma extends the bound to affine images. On the cube a deterministic design fixed in advance attains the rate. On the ball, by contrast, such a design needs $\Theta(d^{3/2}/\eps^2)$ samples, a randomized design fixed in advance $\Theta(d\log d/\eps^2)$, and an adaptive learner $\Theta(d/\eps^2)$; the logarithmic factor is the cost of preparing for every scale of $\|\theta\|_2$ at once, and becomes $1+\log\min\{d,(R/\eps)^2\}$ when $\|\theta\|_2\le R$ is known with $R\ge6\eps$. For the cube we also settle the joint dependence on $(\eps,\delta)$ outside a narrow range of very small $\delta$, and we give bounds for every action set.
\end{abstract}

\section{Introduction}\label{s:intro}
A linear bandit learner chooses actions $x_t$ from a known compact set $\cX\subset\R^d$ that spans $\R^d$ and observes $\langle x_t,\theta\rangle$ plus standard Gaussian noise. The classical pure-exploration goal is \emph{identification}: output an action whose value is within $\eps$ of
\[
h_\cX(\theta)=\max_{x\in\cX}\langle x,\theta\rangle .
\]
A weaker goal is \emph{valuation}: output a number within $\eps$ of $h_\cX(\theta)$, without committing to an action. Valuation lets a learner compare families of options before committing to any of them. It is the step behind the polynomial speedup of adaptive over non-adaptive identification found by \citet[Theorem~7]{mxj}: on a union of orthogonal balls, their algorithm first estimates the optimal value of each ball, which is cheap, and then identifies an action only within the ball with the largest estimate. Whether such screening pays off on other action sets depends on how much cheaper valuation is than identification there. Valuation also has a direct reading on $\{0,1\}^d$, the set of all subsets of $d$ options with additive effects: its value $\sum_j\max(\theta_j,0)$ is the total gain available from switching on the right options, which one may want to size before searching for the configuration that achieves it. Valuation is never much harder than identification: an $\eps/2$-optimal action plus $O(\log(1/\delta)/\eps^2)$ further samples gives the value (\cref{p:valid}). The question is how much easier it can be.

On the unit Euclidean ball, valuation means estimating $\|\theta\|_2$, and \citet[Theorem~8]{mxj} gave an adaptive algorithm using $O(d\log(1/\delta)/\eps^2)$ samples, while identification requires order $d^2/\eps^2$ samples even for adaptive algorithms (their Table~1). They asked whether the minimax sample complexity of valuation is $O(d\log(1/\delta)/\eps^2)$ for \emph{every} action set.

\begin{table}[t]
\centering\small\setlength{\tabcolsep}{5pt}
\renewcommand{\arraystretch}{1.25}
\begin{tabular}{@{}lcccc@{}}\toprule
Action set & Value $h_\cX(\theta)$ & Identification & Valuation & Ratio\\\midrule
Cross-polytope vertices $\{\pm e_1,\dots,\pm e_d\}$ & $\|\theta\|_\infty$ & $\Theta(d/\eps^2)$ & $\Theta(d/\eps^2)$ & $\Theta(1)$\\
Unit Euclidean ball & $\|\theta\|_2$ & $\Theta(d^2/\eps^2)$ & $\Theta(d/\eps^2)$ & $\Theta(d)$\\
Cube vertices $\cube$ & $\|\theta\|_1/\sqrt d$ & $\Theta(d^2/\eps^2)$ & $\Theta(d^2/(\eps^2\log d))$ & $\Theta(\log d)$\\\bottomrule
\end{tabular}

\medskip
\begin{tabular}{@{}lccc@{}}\toprule
Valuation & Deterministic, fixed in advance & Randomized, fixed in advance & Adaptive\\\midrule
Unit Euclidean ball & $\Theta(d^{3/2}/\eps^2)$ & $\Theta(d\log d/\eps^2)$ & $\Theta(d/\eps^2)$\\
Cube vertices $\cube$ & \multicolumn{3}{c}{$\Theta(d^2/(\eps^2\log d))$ in all three classes}\\\bottomrule
\end{tabular}
\caption{Top: minimax sample complexity of identification (outputting an $\eps$-optimal action) and valuation (estimating $h_\cX(\theta)$ within $\eps$) at fixed $\delta\in(0,1/2)$, for $\eps\le1$ and $d\to\infty$ (\cref{t:table}). Bottom: valuation by sampling class (\cref{t:main,t:ball}); the ball rates are for each fixed $\delta\in(0,1/4]$, $\eps\le1$, $d\ge800$ and unrestricted $\theta$.}\label{tab:three}
\end{table}

\paragraph{Main result.} The answer is no, and the saving over identification is a property of the geometry of $\cX$: a factor $d$ on the ball, $\log d$ on the cube and a constant on the cross-polytope (\cref{tab:three}). On the sign hypercube $\cube=\{-1/\sqrt d,+1/\sqrt d\}^d$, the optimal value is $h_{\cube}(\theta)=\|\theta\|_1/\sqrt d$, and for every fixed confidence level $\delta\in(0,1/2)$ the minimax sample complexity satisfies
\[
\Tstar(\cube,\eps,\delta)\;\asymp\;\frac{d^2}{\eps^2\log d}\qquad(0<\eps\le1,\ d\to\infty)
\]
(\cref{t:main}). Jointly in $(\eps,\delta)$ the rate is $d^2/(\eps^2\log d)+d\log(1/\delta)/\eps^2$, unless $\log(1/\delta)$ lies between $d^{1-o(1)}$ and $d$ (\cref{c:joint} in \cref{s:upper}). The upper bound uses a deterministic, non-adaptive query design, so on the cube, at fixed confidence and in the ranges of $\delta$ covered by \cref{c:joint}, neither adaptivity nor randomized sampling improves the rate beyond constant factors. The hard instances are not large: their optimal values are $O(\eps\log d)$ (\cref{r:bounded}). The consequences are the following.
\begin{enumerate}
\item \emph{The rate holds for every full-dimensional affine image of the cube} (\cref{t:affine}), including $\{0,1\}^d$. More generally, the cost of valuation can only decrease under linear maps (\cref{p:invariance}).
\item \emph{Every action set costs between order $d/\eps^2$ and order $d^2/\eps^2$.} For every compact spanning $\cX$ the cost is at least $d\log(1/(2.4\delta))/(2\eps^2)$ and at most $(2d^2+4d\log(1/\delta))/\eps^2+d(d+1)/2+1$ (\cref{p:all}). Centered ellipsoids attain the lower end; full-dimensional affine images of the cube come within a factor $\log d$ of the upper end, and whether any set costs more than the cube is open.
\item \emph{The saving is not set by smoothness alone} (\cref{t:table}). The cross-polytope's value $\|\theta\|_\infty$ is as nonsmooth as the cube's, yet valuation there saves only a constant factor, because identification is already cheap.
\item \emph{Other geometries.} Products of $m$ Euclidean balls with $m\gg\sqrt{d\log d}$ and every $\ell_q$ ball with $2<q<\infty$ also need superlinearly many samples (\cref{p:blocks,p:lq} in \cref{s:blockproofs}).
\end{enumerate}

\paragraph{Second result: what makes valuation cheap on the ball.} The algorithm of \citet{mxj} for the ball is adaptive. \Cref{t:ball} separates the two resources it could rely on. On the unit ball and at fixed confidence, a deterministic design fixed in advance needs order $d^{3/2}/\eps^2$ samples, a design fixed in advance but drawn at random needs order $d\log d/\eps^2$, and an adaptive learner needs order $d/\eps^2$ \citep{mxj}, even one that uses no private randomness. The polynomial gap comes from directions that a fixed design measures poorly, which randomization hides. The logarithmic gap is the cost of preparing for every scale of $\|\theta\|_2$ between $\eps$ and $\eps\sqrt d$ at once: when $\|\theta\|_2\le R$ is known with $R\ge6\eps$ it becomes $1+\log\min\{d,(R/\eps)^2\}$, while the polynomial gap remains. The lower bound for randomized designs charges the trace of the information matrix against all dyadic norm scales simultaneously (\cref{s:ball}). On the cube, by contrast, a deterministic design fixed in advance already attains the optimal rate.

\paragraph{Why the cube is hard, and the technique.} On the ball the squared value $\sum_j\theta_j^2$ is a quadratic polynomial in $\theta$, which noisy linear observations estimate without bias. On the cube the value is a sum of $d$ absolute values, and no polynomial of low degree approximates $|u|$ well near zero; with non-adaptive Gaussian observations of $n$ coordinates this makes the error for $\frac1n\sum_i|\theta_i|$ of order $1/\sqrt{\log n}$, against $1/\sqrt n$ for a linear functional, through pairs of priors that agree on their first $\Theta(\log n)$ moments \citep{cailow}. The question is whether an adaptive learner can avoid this cost. On the cube it cannot: every vertex puts weight exactly $1/\sqrt d$ on every coordinate, so if all coordinates but $\theta_j$ were revealed, the whole interaction could be simulated from one Gaussian observation of $\theta_j$ with variance $d/T$ (\cref{l:sim}). Switching the prior one coordinate at a time costs a factor $d$ (\cref{l:hybrid}), which matching $O(\log d)$ moments makes affordable. A projection lemma (\cref{p:invariance}(b)) transfers the bound to affine images. The upper bound uses a Hadamard design and a split-sample polynomial estimator; clipping the polynomial's deviation from $|v_j|$, rather than the polynomial itself, gives explicit constants and the right dependence on $\delta$.

The simulation argument resembles lower bounds for adaptive sensing \citep{acd,castro,davenport}, closest to the constrained setting of \citet{davenport}, where adaptivity gains little when every allowed measurement spreads its energy over many coordinates. General frameworks for lower bounds with interaction \citep{chen24} still require a bound on how well an adaptive learner can distinguish the two transcript laws; \cref{l:sim,l:hybrid} supply that bound for the cube. The combination with moment-matching priors appears to be new; \citet{mxj} cite \citet{cailow} and still pose the question.

\paragraph{An elementary proof.} A simpler argument with two explicit three-point priors shows that $d^{3/2}/(65\eps^2)$ samples are necessary for all $d\ge200$ and $\delta\le0.1$ (\cref{t:elem} in \cref{s:elem}); this exceeds $d/\eps^2$ once $d>4{,}225$.

\paragraph{Related work.}
\emph{Pure exploration in linear bandits.} Identification has been studied through experimental design \citep{soare,fiez,degenne}. \citet{mxj} determine the minimax rate of non-adaptive fixed-design methods, $\Theta((d\log(1/\delta)+w(\cX)^2)/\eps^2)$ with a linear-invariant Gaussian width $w(\cX)\le O(d)$, and show that adaptivity helps by at most logarithmic factors on several sets including the cube. In the multi-armed case identification costs $\Theta(n\log(1/\delta)/\eps^2)$ for $n$ arms \citep{evendar,mannor}.
\emph{Estimating the optimal value.} \citet{kvb} showed that in disjoint linear contextual bandits the optimal policy value can be estimated with sublinearly many samples in the dimension, before the optimal policy is learnable; \citet{lee} showed that in general linear contextual bandits this is impossible without further assumptions and possible under stronger ones. Those works concern contexts and a finite number of arms; here the action set is fixed and the question is how its geometry sets the cost.
\emph{Nonsmooth functional estimation.} Estimating $\ell_r$ norms and other nonsmooth functionals via best polynomial approximation goes back to \citet{lns} and was made sharp for the $\ell_1$ norm by \citet{cailow}; moment matching through polynomial approximation is now standard \citep{jiao,wuyang}, and \citet{cct} study minimax rates for $\sum_i|\theta_i|^\gamma$, $\gamma>0$, and for $\ell_\gamma$ norms, $\gamma\ge1$, with moment-matching priors for every $\gamma>0$; \cref{p:lq} uses priors of this kind and transfers them to adaptive linear measurements. All of these concern non-adaptive observations. A closely related comparison under noisy measurements is by \citet{tbr}: for the $\mathcal H_\infty$ norm of a finite impulse response filter of length $r$, norm estimation is no more efficient than identifying the filter under passive sampling, and at most a factor $\log r$ more efficient under active sampling, a bound of the same logarithmic form as our cube result, for a different functional and observation model.
\emph{Adaptive sensing.} \citet{acd} show that adaptive linear measurement offers limited gains for estimating sparse vectors under an energy constraint, \citet{castro} characterizes the gains of adaptive sensing for detection and support recovery, which can be large, \citet{davenport} show that adaptivity gains little when the allowed measurements are constrained, and \citet{pricewoodruff} show that for stable sparse recovery from noiseless linear measurements adaptivity gains at most polylogarithmic factors. These results concern recovering a vector or its support, the analogue of identification, and say nothing about valuation: on the ball valuation costs a factor $d$ less than identification \citep{mxj}.
\emph{Information-based complexity.} Comparing deterministic, randomized and adaptive algorithms is a classical theme of information-based complexity \citep{plaskota}, recently studied for linear problems with arbitrary linear measurements \citep{knw24,knu25}. Without noise, \citet{krieg26} shows that estimating a norm from linear measurements amounts to computing the supremum of a class of linear functions, and that for randomized algorithms the worst-case expected error of finding a maximizer with $n$ queries can exceed that of computing the supremum by a factor of order $n/\log n$, while for deterministic algorithms the two errors agree up to constant factors; this is the exact-information counterpart of our comparison of valuation with identification. With Gaussian noise the length of a query sets how informative it is, and repeating a query to reduce noise costs samples, so exact-information results do not give our rates. The difference is visible on the ball: without noise, adaptivity improves the worst-case error of deterministic algorithms at a fixed number of queries by at most a factor of two on convex and symmetric classes \citep[Proposition~2.2]{krieg26}, whereas with noise an adaptive learner with no private randomness needs order $d/\eps^2$ samples against $d^{3/2}/\eps^2$ for a deterministic design fixed in advance (\cref{t:ball}). Noise itself can serve as randomness for an adaptive learner, for example by querying $x=0$.

\paragraph{Organization.} \Cref{s:setting} fixes the model and \cref{s:results} states the results. \Cref{s:tools} proves the simulation and hybrid lemmas, \cref{s:sharp} uses them to prove \cref{t:main}(a), and \cref{s:ball} proves the lower bounds on the ball. \Cref{s:outline} outlines the remaining proofs, which are given in full in the appendices, and \cref{s:open} lists open problems.

\section{Setting}\label{s:setting}
Fix a compact set $\cX\subset\R^d$ spanning $\R^d$ and an unknown $\theta\in\R^d$, with no constraint on $\theta$. At rounds $t=1,\dots,T$ the learner chooses $x_t\in\cX$ as a measurable function of the past actions and observations and of independent private randomness, and observes
\[
Y_t=\langle x_t,\theta\rangle+Z_t,\qquad Z_t\overset{\text{iid}}{\sim}\cN(0,1).
\]
After $T$ rounds it outputs $\hat h\in\R$. It is \emph{$(\eps,\delta)$-correct with budget $T$} if $\Pr_\theta\big(|\hat h-h_\cX(\theta)|>\eps\big)\le\delta$ for every $\theta\in\R^d$. Let $\Tstar(\cX,\eps,\delta)$ be the smallest $T$ for which such a learner exists. A learner is \emph{non-adaptive} if its actions $(x_1,\dots,x_T)$ are a measurable function of its private randomness alone, and \emph{deterministic non-adaptive} if they are fixed in advance; in both cases the output may use all observations and the private randomness. A learner can ignore extra samples, so correctness at budget $T$ implies correctness at every larger budget. \Cref{r:stopping} treats random stopping times. Since $h_\cX=h_{\conv(\cX)}$ and a learner on $\cX$ is also a learner on $\conv(\cX)$, $\Tstar(\conv(\cX),\eps,\delta)\le\Tstar(\cX,\eps,\delta)$.

For the cube $\cube=\{-1/\sqrt d,1/\sqrt d\}^d$ we write $\Tstar(d,\eps,\delta)=\Tstar(\cube,\eps,\delta)$; here $h_{\cube}(\theta)=\|\theta\|_1/\sqrt d$. We write $\varphi$ for the standard normal density, $H_m$ for the probabilists' Hermite polynomials, so that $\varphi^{(m)}=(-1)^mH_m\varphi$ and $\E H_m(Z)^2=m!$, and
\[
\mathcal E_k=\min_{p\in\mathcal P_k}\max_{u\in[-1,1]}\big|\,|u|-p(u)\big|
\]
for the error of best uniform approximation of $|u|$ by polynomials of degree at most $k$ (\citet{cailow} write $\delta_k$). \citet{bernstein} showed $k\,\mathcal E_k\to\beta^\star$ as $k\to\infty$ through even values, where $\beta^\star=0.28016\ldots$ is Bernstein's constant \citep{vargacarpenter}. We write $\kl(p,q)$ for the relative entropy between Bernoulli distributions. Logarithms are natural.

\needspace{14\baselineskip}
\section{Results}\label{s:results}
\subsection{The cube}
\begin{theorem}[Sharp rate on the cube]\label{t:main}
\begin{enumerate}[label=(\alph*)]
\item Let $c^\star=\beta^{\star2}\log2/(16e)\approx1.25\times10^{-3}$. For every $\delta\in(0,1/2)$ and every $c<c^\star$ there is $d_0(\delta,c)$ such that for all $d\ge d_0$ and all $\eps>0$,
\[
\Tstar(\conv(\cube),\eps,\delta)\;\ge\;c\,\frac{d^2}{\eps^2\log d}.
\]
The same bound holds for $\cube$, and $d_0$ can be taken uniform over $\delta\le1/4$.
\item For all $d\ge1$, $\eps>0$ and $\delta\in(0,1/2)$, with $N=d/\log(4/\delta)$,
\[
\Tstar(d,\eps,\delta)\;\le\;\frac{6300\,d^2}{\eps^2\log(e+N)}+\frac{4d\log(1/\delta)}{\eps^2}+2d.
\]
\end{enumerate}
In particular $\Tstar(d,\eps,\delta)\asymp d^2/(\eps^2\log d)$ for $\eps\le1$ at every fixed $\delta\in(0,1/2)$, which exceeds $d\log(1/\delta)/\eps^2$ by a factor of order $d/\log d$.
\end{theorem}
Since (a) holds for adaptive learners with private randomness and (b) uses a Hadamard query design fixed in advance, adaptive and randomized sampling gain at most constant factors on the cube at fixed confidence, and in the ranges of $\delta$ covered by \cref{c:joint}; the same holds for its affine images (\cref{t:affine}).

\begin{remark}[Bounded parameters]\label{r:bounded}
At the critical budget the priors in the proof of \cref{t:main}(a) satisfy $\|\theta\|_2\le2\eps/\mathcal E_k=O(\eps\log d)$, so the optimal values of the hard instances are $O(\eps\log d)$, and the lower bound holds under a constraint $\|\theta\|_2\le R$ whenever $\eps\le c_0R/\log d$ for a suitable absolute constant $c_0>0$. Those of \cref{t:elem} satisfy $\|\theta\|_2\le16\eps$, so a superlinear lower bound persists inside any ball $\|\theta\|_2\le R$ once $\eps\le R/16$. \Cref{p:invariance,t:affine} use that $\theta$ is unconstrained, since a linear map does not preserve a fixed constraint on $\theta$.
\end{remark}

\subsection{The ball: randomization and adaptivity}
For the unit ball $\mathcal B=\{x\in\R^d:\|x\|_2\le1\}$ the value is $h_{\mathcal B}(\theta)=\|\theta\|_2$. We also allow a known bound $\|\theta\|_2\le R$, with correctness required only for such $\theta$; $R=\infty$ is the unrestricted model.
\begin{theorem}[Randomization and adaptivity on the ball]\label{t:ball}
Let $d\ge800$, $0<\eps\le1$, $0<\delta\le1/4$ and $R\ge6\eps$, with $R=\infty$ allowed. Put $q_\delta=1-2\delta-1/16$ and $L_R=1+\lfloor\log_2\min\{d/800,(R/\eps-5)^2\}\rfloor$. Every $(\eps,\delta)$-correct learner on $\mathcal B$ with budget $T$ satisfies (a) $T\ge q_\delta^2\,d/(4\eps^2)$; (b) $T\ge q_\delta\,d^{3/2}/(16\eps^2)$ if it is deterministic non-adaptive; and (c) $T\ge d\,L_R/(2048\,\eps^2)$ if it is non-adaptive.
Conversely, there are $(\eps,\delta)$-correct learners with budgets $O(d^{3/2}\log(2/\delta)/\eps^2)$ that are deterministic non-adaptive, $O\big(d\,[1+\log\min\{d,(R/\eps)^2\}]\log(2/\delta)/\eps^2\big)$ that are non-adaptive, and $O(d\log(2/\delta)/\eps^2)$ that are adaptive and use no private randomness. Moreover $L_R\ge(1+\log\min\{d,(R/\eps)^2\})/(1+\log1600)$, so at fixed $\delta$ all three bounds are sharp up to constant factors.
\end{theorem}
The adaptive upper bound is due to \citet[Theorem~8]{mxj}; a two-stage estimator whose second query direction is computed from first-stage data also gives it without private randomness (\cref{s:ballproofs}). Running the non-adaptive design of \cref{s:ballproofs} in two batches, a pilot estimate of $\|\theta\|_2^2$ followed by only the matching stage, also costs order $d/\eps^2$, so the logarithmic factor is the price of preparing every scale in advance. \Cref{s:ballproofs} also gives explicit constants at $\delta=1/10$.

\subsection{Linear maps and affine images}
\begin{proposition}[Linear maps]\label{p:invariance}
\begin{enumerate}[label=(\alph*)]
\item For every invertible $B\in\R^{d\times d}$, $\Tstar(B\cX,\eps,\delta)=\Tstar(\cX,\eps,\delta)$. The same holds for $\eps$-optimal action identification.
\item For every linear $L:\R^r\to\R^d$ such that $L^\top\cX$ spans $\R^r$, $\Tstar(L^\top\cX,\eps,\delta)\le\Tstar(\cX,\eps,\delta)$.
\end{enumerate}
\end{proposition}
Part (b) says that projecting the action set can only make valuation easier. It is the tool for transferring lower bounds.

\begin{theorem}[Affine images of the cube]\label{t:affine}
Let $v\in\R^d$, let $B\in\R^{d\times d}$ be invertible, and let $\cX$ be $v+B\cube$ or $v+B\,\conv(\cube)$. For every $\delta\in(0,1/2)$ and every $c<c^\star/4$ there is $d_2(\delta,c)$ such that for all $d\ge d_2$ and $\eps>0$,
\[
c\,\frac{d^2}{\eps^2\log d}\;\le\;\Tstar(\cX,\eps,\delta)\;\le\;C\Big(\frac{d^2}{\eps^2\log(e+d/\log(4/\delta))}+\frac{d\log(4/\delta)}{\eps^2}+d\Big),
\]
with $C$ absolute. Moreover $d_2$ can be taken uniform over $\delta\le1/4$, so together with \cref{p:all} the joint rate of \cref{c:joint} holds for $\cX$ in the same ranges of $\delta$. In particular this holds for the parallelotopes $B\,\conv(\cube)$ and for $\{0,1\}^d=\tfrac12\mathbf 1+\tfrac{\sqrt d}{2}\cube$, whose value is $\sum_j\max(\theta_j,0)$.
\end{theorem}

\subsection{Every action set}
\begin{proposition}[Bounds for every action set]\label{p:all}
For every compact $\cX\subset\R^d$ spanning $\R^d$, every $\eps>0$ and every $\delta\in(0,1/2)$,
\[
\frac{d\,\kl(\delta,1-\delta)}{2\eps^2}\;\le\;\Tstar(\cX,\eps,\delta)\;\le\;\frac{2d^2+4d\log(1/\delta)}{\eps^2}+\frac{d(d+1)}2+1,
\]
and $\kl(\delta,1-\delta)\ge\log(1/(2.4\delta))$. For $\eps\le1$, the lower bound is attained up to constant factors by every centered ellipsoid, by \citet[Theorem~8]{mxj} and \cref{p:invariance}(a), and at fixed $\delta$ every full-dimensional affine image of the cube comes within a factor $\log d$ of the upper bound.
\end{proposition}

\begin{proposition}[Valuation versus identification]\label{p:valid}
Let $\Tstar_{\mathrm{id}}(\cX,\eps,\delta)$ be the minimax budget for outputting $\hat x\in\cX$ with $\langle\hat x,\theta\rangle\ge h_\cX(\theta)-\eps$ with probability at least $1-\delta$. For every compact spanning $\cX$ and all $\eps>0$ and $\delta_1,\delta_2\in(0,1)$,
\[
\Tstar(\cX,\eps,\delta_1+\delta_2)\le\Tstar_{\mathrm{id}}(\cX,\eps/2,\delta_1)+\big\lceil 8\log(2/\delta_2)/\eps^2\big\rceil .
\]
\end{proposition}

\begin{theorem}[Three action sets]\label{t:table}
At fixed $\delta\in(0,1/2)$, for $\eps\le1$ and $d\to\infty$, identification and valuation cost $\Theta(d/\eps^2)$ and $\Theta(d/\eps^2)$ on the cross-polytope vertices $\{\pm e_1,\dots,\pm e_d\}$, $\Theta(d^2/\eps^2)$ and $\Theta(d/\eps^2)$ on the unit Euclidean ball, and $\Theta(d^2/\eps^2)$ and $\Theta(d^2/(\eps^2\log d))$ on the cube vertices $\cube$ (\cref{tab:three}).
\end{theorem}
On the cross-polytope the value is set by one coordinate, which one action measures directly; on the cube it adds up $d$ nonsmooth terms, each measured only weakly by every action.

\section{Adaptive learners see one coordinate through a non-adaptive channel}\label{s:tools}
\begin{lemma}[Simulation]\label{l:sim}
Fix a learner with budget $T$ on $\cube$, a coordinate $j$, and $\theta_{-j}\in\R^{d-1}$. There is a Markov kernel $K_{j,\theta_{-j}}$ from $\R$ to transcripts (actions, observations, private randomness and output) such that, for every $\theta_j\in\R$, if $S\sim\cN(\theta_j,d/T)$ then $K_{j,\theta_{-j}}(S,\cdot)$ has exactly the law of the learner's transcript under parameter $\theta=(\theta_j,\theta_{-j})$. The same holds for learners on $\mathrm{conv}(\cube)$.
\end{lemma}
\begin{proof}
Given $S$, draw $R\sim\cN\big(0,d(I_T-\mathbf 1\mathbf 1^\top/T)\big)$ independently and set $W=S\mathbf 1+R$. Since $S$ and $R$ are independent, $W$ is Gaussian with mean $\theta_j\mathbf 1$ and covariance $(d/T)\mathbf 1\mathbf 1^\top+d(I_T-\mathbf 1\mathbf 1^\top/T)=dI_T$, so $W_1,\dots,W_T$ are independent $\cN(\theta_j,d)$. Run the learner with its own private randomness; when it chooses $x_t$, return
\[
Y'_t=\sum_{i\ne j}x_{ti}\theta_i+x_{tj}W_t .
\]
Conditionally on the past, $x_{tj}W_t\sim\cN(x_{tj}\theta_j,\,d\,x_{tj}^2)=\cN(x_{tj}\theta_j,1)$, independent of the past, because $x_{tj}^2=1/d$. Hence $Y'_t$ has the conditional law of $Y_t$, and by induction over $t$ the simulated transcript has the law of the real one. For actions in $\mathrm{conv}(\cube)$, $x_{tj}^2\le1/d$; add independent $\cN(0,1-d\,x_{tj}^2)$ noise to $Y'_t$.
\end{proof}

For a prior $P$ on $\R$ and $\sigma>0$ write $P*\cN(0,\sigma^2)$ for the law of $\theta_j+\sigma Z$ with $\theta_j\sim P$, $Z\sim\cN(0,1)$ independent. For priors $P_0,P_1$ on $\R$ let $Q_b$ be the transcript law when $\theta$ has independent coordinates with law $P_b$.

\begin{lemma}[Hybrid bound]\label{l:hybrid}
For every learner with budget $T$ on $\cube$ or on $\conv(\cube)$, and $\sigma^2=d/T$,
\[
\TV(Q_0,Q_1)\le d\,\TV\big(P_0*\cN(0,\sigma^2),\,P_1*\cN(0,\sigma^2)\big).
\]
\end{lemma}
\begin{proof}
For $i=0,\dots,d$ let $Q^{(i)}$ be the transcript law when coordinates $1,\dots,i$ have law $P_1$, coordinates $i+1,\dots,d$ have law $P_0$, all independent. Then $Q^{(0)}=Q_0$, $Q^{(d)}=Q_1$. In $Q^{(i-1)}$ and $Q^{(i)}$ the coordinates other than $i$ have the same law $\Pi_{-i}$. Conditionally on $\theta_{-i}$, by \cref{l:sim}, the transcript has law $\int K_{i,\theta_{-i}}(s,\cdot)\,(P_b*\cN(0,\sigma^2))(ds)$ with $b=0$ in $Q^{(i-1)}$ and $b=1$ in $Q^{(i)}$. Total variation does not increase under a Markov kernel and is jointly convex, so
\[
\TV(Q^{(i-1)},Q^{(i)})\le\int\TV\big(P_0*\cN(0,\sigma^2),P_1*\cN(0,\sigma^2)\big)\,\Pi_{-i}(d\theta_{-i}).
\]
The integrand does not depend on $\theta_{-i}$. Sum over $i$ and use the triangle inequality.
\end{proof}

\begin{remark}[Other action sets]\label{r:general}
The proof of \cref{l:sim} uses only $x_{tj}^2\le1/d$. If every action satisfies $|x_j|\le a_j$ for each $j$, the same construction with $S\sim\cN(\theta_j,1/(Ta_j^2))$ simulates the transcript, and the argument of \cref{l:hybrid} bounds $\TV(Q_0,Q_1)$ by the sum over $j$ of the one-coordinate distances with noise variance $1/(Ta_j^2)$. The cube is the case $a_j=1/\sqrt d$; \cref{p:lq} uses the same case.
\end{remark}

We use two further facts. For any test $\psi$ based on the transcript, $Q_0(\psi=1)+Q_1(\psi=0)\ge1-\TV(Q_0,Q_1)$ \citep[Chapter~2]{tsybakov}. And for probability measures $\mu_0,\mu_1$ on $[-L,L]$ whose moments agree through order $k$, Taylor's formula with integral remainder at order $m=k+1$ cancels every term of degree at most $k$, which gives
\begin{equation}\label{e:taylor}
\TV\big(\mu_0*\cN(0,1),\mu_1*\cN(0,1)\big)\le\frac{\|\varphi^{(m)}\|_1}{2\,m!}\Big(\int|u|^m\mu_0(du)+\int|u|^m\mu_1(du)\Big),
\end{equation}
where
\begin{equation}\label{e:hermite}
\|\varphi^{(m)}\|_1=\E|H_m(Z)|\le\sqrt{m!},
\end{equation}
the last inequality by Cauchy--Schwarz. Indeed $\varphi(z-u)=\sum_{l\le k}(-u)^l\varphi^{(l)}(z)/l!+R_m(z,u)$ with $\int|R_m(z,u)|\,dz\le|u|^m\|\varphi^{(m)}\|_1/m!$.

\section{Proof of \texorpdfstring{\cref{t:main}(a)}{Theorem 1(a)}}\label{s:sharp}
The proof of \cref{t:elem} follows the same steps with two explicit three-point priors and $m=4$ in \eqref{e:taylor}; it is given in \cref{s:elem}.

\paragraph{Priors.} Let $k$ be even and $m=k+1$. By \citet[Lemma~1]{cailow} there are probability measures $\nu_0,\nu_1$ on $[-1,1]$, symmetric about zero, with equal moments through order $k$ and
\[
\int|u|\,\nu_1(du)-\int|u|\,\nu_0(du)=2\mathcal E_k .
\]
Fix $T$, set $\sigma^2=d/T$ and $M=\sqrt m/(2\sqrt e)$, and let $P_b$ be the law of $\sigma MV$ with $V\sim\nu_b$. After dividing by $\sigma$, \eqref{e:taylor} and $m!\ge(m/e)^m$ give
\[
\TV\big(P_0*\cN(0,\sigma^2),P_1*\cN(0,\sigma^2)\big)\le\frac{M^m}{\sqrt{m!}}\le\Big(\frac{M\sqrt e}{\sqrt m}\Big)^m=2^{-m},
\]
so \cref{l:hybrid} gives $\TV(Q_0,Q_1)\le d\,2^{-m}$.

\paragraph{The values separate.} Under $P_b^{\otimes d}$, $h=(\sigma M/\sqrt d)\sum_j|V_j|$ with $|V_j|\in[0,1]$ independent. The means satisfy $\mu_1-\mu_0=2\sigma M\sqrt d\,\mathcal E_k=:\Delta$. A deviation of $h$ by $\Delta/4$ is a deviation of $\sum_j|V_j|$ by $d\mathcal E_k/2$, so by Hoeffding's inequality
\[
\Pr_b\big(|h-\mu_b|\ge\Delta/4\big)\le\eta:=2\exp(-d\,\mathcal E_k^2/2).
\]

\paragraph{Testing.} Suppose a learner is $(\eps,\delta)$-correct with budget $T$ and $\eps<\Delta/4$. The test that rejects $P_0$ when $\hat h>(\mu_0+\mu_1)/2$ has error probabilities summing to at most $2\delta+2\eta$. Therefore $2\delta+2\eta\ge1-d\,2^{-m}$. Given $\delta<1/2$, put $\tau=(1-2\delta)/2$ (for $\delta\le1/4$ one may fix $\tau=1/4$, which makes $d_0$ uniform in $\delta$) and choose $k$ as the smallest even integer with $d\,2^{-(k+1)}\le\tau$. Then $k=\log_2 d+O_\delta(1)$, so $\mathcal E_k=(1+o(1))\beta^\star/k$ and $d\mathcal E_k^2\to\infty$; for large $d$, $2\eta<\tau$ and the inequality fails. Hence no correct learner exists when $\eps<\Delta/4$, that is, when
\[
T<\frac{d^2M^2\mathcal E_k^2}{4\eps^2}=\frac{m\,\mathcal E_k^2}{16e}\cdot\frac{d^2}{\eps^2}=(1+o(1))\frac{\beta^{\star2}\log2}{16e}\cdot\frac{d^2}{\eps^2\log d}.
\]
Since \cref{l:sim,l:hybrid} hold for learners on $\conv(\cube)$, the argument applies to them as well, and $\Tstar(d,\eps,\delta)\ge\Tstar(\conv(\cube),\eps,\delta)$ by \cref{s:setting}. This proves part (a). \qed

\section{Lower bounds on the ball}\label{s:ball}
Let $X\in\R^{T\times d}$ be the matrix of queries and $A=X^\top X$, so $\mathrm{tr}(A)\le T$. Two facts are used throughout. If $\theta$ is a standard Gaussian vector in a $k$-dimensional subspace scaled by $\rho/\sqrt k$, then $\E\|\theta\|_2^2=\rho^2$ and $\mathrm{Var}\|\theta\|_2^2=2\rho^4/k$. Since $|\|\theta\|_2-\rho|\ge\eps$ forces $|\|\theta\|_2^2-\rho^2|\ge\eps\rho$, Chebyshev's inequality gives
\begin{equation}\label{e:normconc}
\Pr\big(|\|\theta\|_2-\rho|\ge\eps\big)\le\frac{2\rho^2}{k\eps^2},\qquad\text{and for }\rho=4\eps,\quad\Pr\big(\|\theta\|_2\notin(3\eps,5\eps)\big)\le\frac{512}{49k}.
\end{equation}
Given a fixed design and $\theta\sim\cN(0,\Sigma)$, the observations are exactly $\cN(0,I_T+X\Sigma X^\top)$. In each part a test is built from an $(\eps,\delta)$-correct estimator, and under a Gaussian prior correctness is used only on a set that has prior probability at least $15/16$ and lies inside $\{\|\theta\|_2\le R\}$. In parts (a) and (b) the null hypothesis is $\theta=0$, so the two errors are at most $\delta$ and $\delta+1/16$ and the transcript laws have total variation at least $q_\delta$; in part (c) both hypotheses are Gaussian priors, both errors are at most $\delta+1/16$, and the total variation is at least $1-2\delta-1/8\ge3/8$.

\paragraph{Part (a).} Compare $\theta=0$ with $\theta\sim\cN(0,16\eps^2I_d/d)$, which by \eqref{e:normconc} with $k=d$ puts probability at least $15/16$ on $\{3\eps<\|\theta\|_2<5\eps\}$, using the test $\{\hat h>3\eps/2\}$. With $P_0$ the transcript law at $\theta=0$ and $Q$ the mixture over the prior, convexity of relative entropy in its second argument and the divergence decomposition give $\KL(P_0\|Q)\le\E_\theta\KL(P_0\|P_\theta)=\tfrac12\E_\theta\E_0\sum_t\langle x_t,\theta\rangle^2\le8\eps^2T/d$; the actions are those of the learner under the null, and the separately integrated $\theta$ is independent of them. Pinsker's inequality gives (a).

\paragraph{Part (b).} Let $r=\lceil d/2\rceil$ and let $H$ be spanned by eigenvectors of the $r$ smallest eigenvalues $\lambda_1\le\dots\le\lambda_r$ of $A$; since $\mathrm{tr}(A)\le T$, each is at most $2T/d$. Compare $\theta=0$ with $\theta\sim\cN(0,16\eps^2P_H/r)$, where $P_H$ projects onto $H$; since $r\ge400$, \eqref{e:normconc} again gives probability at least $15/16$ on $\{3\eps<\|\theta\|_2<5\eps\}$. With $u_i=16\eps^2\lambda_i/r$ and $u-\log(1+u)\le u^2/2$, the relative entropy is $\tfrac12\sum_{i\le r}(u_i-\log(1+u_i))\le\tfrac14\sum_iu_i^2\le512\eps^4T^2/d^3$, and Pinsker's inequality gives (b). The subspace $H$ depends on the design, so this argument does not apply to randomized designs.

\begin{lemma}[Dyadic information budget]\label{l:dyadic}
For every $b\ge0$ and integer $L\ge1$,
\[
\sum_{j=0}^{L-1}\frac{2^jb^2}{(1+2^jb)^2}\le4b.
\]
\end{lemma}
\begin{proof}
Factor out $b$ and put $z_j=2^jb$. Where $z_j\le1$ use $z_j/(1+z_j)^2\le z_j$, and elsewhere $z_j/(1+z_j)^2\le1/z_j$; each geometric sum is at most $2$.
\end{proof}
\paragraph{Part (c).} Let $U$ be the private seed; given $U$ the design $X=X(U)$ is fixed. Put $b_i=\eps^2\lambda_i(A)/d$, so $\sum_ib_i\le\eps^2T/d$ for every seed. For each dyadic $s=2^j$, $j<L_R$, compare the priors $\cN(0,\rho_b^2I_d/d)$ with $\rho_0=\eps\sqrt s$ and $\rho_1=\eps(\sqrt s+4)$, which do not depend on $U$. Since $s\le d/800$, \eqref{e:normconc} with $k=d$ gives $\Pr(|\|\theta\|_2-\rho_b|\ge\eps)\le50/800=1/16$, and $\rho_1+\eps\le R$ by the definition of $L_R$. The test $\{\hat h>\rho_0+2\eps\}$ separates the two good sets, so the transcript laws $Q_0,Q_1$, seed included, satisfy $\TV(Q_0,Q_1)\ge3/8$ and $\KL(Q_1\|Q_0)\ge9/32$. Given $U$, the covariance eigenvalue ratios are $1+t_i$ with $t_i=(8\sqrt s+16)b_i/(1+sb_i)\le24\sqrt s\,b_i/(1+sb_i)$, and the seed has the same law under both priors, so
\[
\frac9{32}\le\KL(Q_1\|Q_0)=\frac12\E_U\sum_i\big(t_i-\log(1+t_i)\big)\le144\,\E_U\sum_i\frac{sb_i^2}{(1+sb_i)^2}.
\]
Summing over the $L_R$ scales and applying \cref{l:dyadic} gives $L_R/512\le4\E_U\sum_ib_i\le4\eps^2T/d$, which is (c). \qed

\section{Outline of the remaining proofs}\label{s:outline}
\paragraph{\Cref{t:main}(b).} A Sylvester--Hadamard design turns $T$ queries into $\hat\theta\sim\cN(\theta,(d/T)I_d)$, which reduces the problem to estimating $\frac1d\sum_j|\mu_j|$ from $y\sim\cN(\mu,I_d)$. For $N=d/\log(4/\delta)<e^{25}$ the plug-in estimator suffices. Otherwise $y$ is split into independent copies $u$ and $v$, and coordinate $j$ contributes $|v_j|$ plus a correction: an unbiased Hermite-polynomial estimate of a degree-$2K$ Chebyshev approximation to $|m_j|$, minus $|v_j|$, clipped at $e^{O(K)}$ and used only when $|u_j|=O(\sqrt K)$. With $K$ of order $\log N$ the bias is $O(1/\sqrt K)$, and Bernstein's inequality and Gaussian concentration control the fluctuations (\cref{s:upper}).

\paragraph{Linear maps and affine images.} For \cref{p:invariance}(b), a learner for $\cX$ runs on $L^\top\cX$ by querying $L^\top x$ whenever it would query $x$, since $\langle L^\top x,\alpha\rangle=\langle x,L\alpha\rangle$ and $h_\cX(L\alpha)=h_{L^\top\cX}(\alpha)$. For the lower bound of \cref{t:affine}, after reducing to $v+\cube$ with $v_1\ge\dots\ge v_d\ge0$, a map $L$ that pairs coordinates $2i-1$ and $2i$ and satisfies $L^\top v=0$ sends the set onto a box in dimension $\lfloor d/2\rfloor$, an invertible linear image of $\conv(\cX_{\lfloor d/2\rfloor})$, so \cref{t:main}(a) applies (\cref{s:affine}). For the upper bound, with $v'=B^{-1}v$ and $x\in\cube$, the queries $v'+x$ and $v'-x$ give independent observations of $\langle x,\theta\rangle$ and $\langle v',\theta\rangle$, so running the estimator of \cref{t:main}(b) at accuracy $\eps/2$ through such pairs, plus $O(\log(1/\delta)/\eps^2)$ pairs for $\langle v',\theta\rangle$, gives the upper bound (\cref{s:extensions}).

\paragraph{Every action set.} Both bounds of \cref{p:all} use a G-optimal design $\pi$ from the Kiefer--Wolfowitz theorem, with $V=\sum_x\pi(x)xx^\top$ and $\max_{x\in\cX}x^\top V^{-1}x=d$. For the lower bound, some support point $x^\ast$ of $\pi$ receives little expected information under $\theta=0$; the alternative $\theta^\ast$ proportional to $V^{-1}x^\ast$ has value $2(1+\eta)\eps$ for a small $\eta>0$, and the divergence decomposition bounds the relative entropy between the two transcript laws by $2(1+\eta)^2\eps^2T/d$. The upper bound is the plug-in estimator $h_\cX(\hat\theta)$ under the design, with Gaussian concentration of the norm of a standard Gaussian vector. \Cref{p:valid} queries the identified action again, and \cref{t:table} combines these results with known identification rates (\cref{s:extensions}).

\paragraph{Upper bounds on the ball.} The deterministic design is the Hadamard design of \cref{t:main}(b) with the debiased estimate $\|\hat\theta\|_2^2-d\sigma^2$ of $\|\theta\|_2^2$. The randomized design prepares, for each of the order $\log d$ dyadic scales of $\|\theta\|_2$, a bank of random sign directions costing order $d/\eps^2$ queries, whose unbiased estimate of $\|\theta\|_2^2$ is accurate when $\|\theta\|_2$ is at that scale, together with a full Hadamard bank for large norms. All bank and pilot queries are fixed before any data are observed; after the data are collected, the independent pilot selects which bank estimate to report; choosing an estimate after the data are in does not make the design adaptive. An adaptive learner can instead collect the pilot first and measure only at the selected scale, which removes the factor $\log d$ (\cref{s:ballproofs}).

\section{Open problems}\label{s:open}
Three questions stand out. First, which property of an action set determines the cost of valuation? By \cref{p:invariance} it must be invariant under invertible linear maps and monotone under projections, and by \cref{t:table} it is not the smoothness of $h_\cX$ alone; it must account both for how many nonsmooth terms make up $h_\cX$ and for how much information one action carries about each. Second, when do randomization and adaptivity help? On the cube neither improves the rate, while on the ball randomization saves a polynomial factor and adaptivity a further logarithmic one; which property of $\cX$ decides this is open, as is the role of each resource for identification. Third, is any set harder than the cube? The gap between \cref{t:affine} and \cref{p:all} is a factor $\log d$. The products of balls and $\ell_q$ balls of \cref{s:blockproofs} also leave polynomial gaps, and the joint dependence on $(\eps,\delta)$ remains open when $\log(1/\delta)$ lies between $d^{1-o(1)}$ and $d$ (\cref{c:joint}).

\paragraph{Use of AI tools.} The author used large language model assistants in preparing this work, including drafting and checking text and proofs; the author takes full responsibility for its content.

\clearpage
\appendix
\crefalias{section}{appendix}
\crefalias{subsection}{appendix}

\section{The joint rate and the proof of \texorpdfstring{\cref{t:main}(b)}{Theorem 1(b)}}\label{s:upper}
\begin{corollary}[Joint dependence on $\eps$ and $\delta$]\label{c:joint}
Fix $\alpha\in(0,1)$. There are $c>0$, $C_\alpha$ and $d_\alpha$ such that for all $d\ge d_\alpha$, $\eps\in(0,1]$ and $\delta\in(0,1/4]$ with $\delta\ge\exp(-d^{1-\alpha})$ or $\delta\le\exp(-d)$,
\[
c\Big(\frac{d^2}{\eps^2\log d}+\frac{d\log(1/\delta)}{\eps^2}\Big)\;\le\;\Tstar(d,\eps,\delta)\;\le\;C_\alpha\Big(\frac{d^2}{\eps^2\log d}+\frac{d\log(1/\delta)}{\eps^2}\Big).
\]
\end{corollary}
\begin{proof}
The lower bound combines \cref{t:main}(a), whose $d_0$ is uniform over $\delta\le1/4$, with \cref{p:all} and $\log(1/(2.4\delta))\ge0.36\log(1/\delta)$ for $\delta\le1/4$. For the upper bound, if $\delta\ge\exp(-d^{1-\alpha})$ then $N\ge d^\alpha/2$ for large $d$, so $\log(e+N)\ge\frac\alpha2\log d$; if $\delta\le\exp(-d)$ then $d^2\le d\log(1/\delta)$. In both cases $2d\le2d^2/(\eps^2\log d)$.
\end{proof}

\paragraph{Design.} Let $D$ be the smallest power of two with $D\ge d$, so $D<2d$, and let $H\in\{\pm1\}^{D\times D}$ be a Sylvester--Hadamard matrix, so $H^\top H=DI_D$. The rows of the first $d$ columns of $H$, divided by $\sqrt d$, lie in $\cube$. Query each of these $D$ rows $T/D$ times, for $T$ a multiple of $D$. The design matrix $A\in\R^{T\times d}$ satisfies $A^\top A=(T/d)I_d$, so least squares gives $\hat\theta\sim\cN(\theta,\sigma^2I_d)$ with $\sigma^2=d/T$. Put $y=\hat\theta/\sigma\sim\cN(\mu,I_d)$ with $\mu=\theta/\sigma$ and $\Psi(\mu)=\frac1d\sum_j|\mu_j|$, so that $h_{\cube}(\theta)=\sigma\sqrt d\,\Psi(\mu)$. It suffices to estimate $\Psi(\mu)$ within $\tau:=\eps/(\sigma\sqrt d)=\eps\sqrt T/d$ with probability at least $1-\delta$. Let $L=\log(4/\delta)$ and $N=d/L$.

\paragraph{Case $N<e^{25}$: plug-in.} Output $\hat h=\sigma\sqrt d\cdot\frac1d\sum_j|y_j|$. Writing $y=\mu+Z$, $|\hat h-h_{\cube}(\theta)|\le\sigma\,d^{-1/2}\sum_j|Z_j|$. The map $z\mapsto d^{-1/2}\|z\|_1$ is $1$-Lipschitz with mean $\sqrt{2d/\pi}\le\sqrt d$, so by Gaussian concentration \citep[Theorem~5.6]{blm} the error is at most $\sigma(\sqrt d+\sqrt{2\log(1/\delta)})$ with probability at least $1-\delta$. This is at most $\eps$ once $T\ge(2d^2+4d\log(1/\delta))/\eps^2$; rounding up to a multiple of $D$ adds less than $2d$. Since $\log(e+N)<25.01$, $2d^2<51\,d^2/\log(e+N)$, which proves the claim in this case.

\paragraph{Case $N\ge e^{25}$: split polynomial estimator.} Set
\[
K=\lfloor\tfrac15\log N\rfloor\ge5,\qquad A=\sqrt{12K},\qquad M=2A=\sqrt{48K},\qquad B=64\,e^{4.5K}.
\]
\emph{Sample splitting.} Draw $w\sim\cN(0,I_d)$ independently and set $u=(y+w)/\sqrt2$, $v=(y-w)/\sqrt2$. Then $u_1,\dots,u_d,v_1,\dots,v_d$ are independent with $u_j,v_j\sim\cN(m_j,1)$, where $m_j=\mu_j/\sqrt2$, and $\Psi(\mu)=\sqrt2\,\bar\Psi$ with $\bar\Psi=\frac1d\sum_j|m_j|$.

\emph{Polynomial.} Let $q_K(x)=\frac2\pi+\frac4\pi\sum_{k=1}^K\frac{(-1)^{k+1}}{4k^2-1}T_{2k}(x)=\sum_{j=0}^Kb_{2j}x^{2j}$ be the truncated Chebyshev series of $|x|$ on $[-1,1]$, let $P(m)=M\,q_K(m/M)=\sum_jb_{2j}M^{1-2j}m^{2j}$, and let $p_K(v)=\sum_jb_{2j}M^{1-2j}H_{2j}(v)$. Since $\E H_n(m+Z)=m^n$, $\E p_K(v)=P(m)$ when $v\sim\cN(m,1)$. The estimator is
\[
g(u_j,v_j)=|v_j|+D_j,\qquad D_j=\mathrm{clip}_B\big(p_K(v_j)-|v_j|\big)\,\mathbf 1\{|u_j|\le A\},
\]
and the output is $\hat h=\sigma\sqrt{2d}\cdot\frac1d\sum_jg(u_j,v_j)$,
with $\mathrm{clip}_B(x)=\max(-B,\min(B,x))$. Clipping the difference from $|v_j|$, rather than splitting $g$ into a polynomial part and an absolute-value part, keeps the unbounded part of $g$ a Lipschitz function of $v$.

\emph{Approximation.} Since $|x|=\frac2\pi+\frac4\pi\sum_{k\ge1}\frac{(-1)^{k+1}}{4k^2-1}T_{2k}(x)$ on $[-1,1]$ and $|T_{2k}|\le1$ there, and $\sum_{k>K}\frac1{4k^2-1}=\frac1{2(2K+1)}$,
\begin{equation}\label{e:approx}
|P(m)-|m||\le\frac{2M}{\pi(2K+1)}\le\frac{2.21}{\sqrt K}\qquad(|m|\le M).
\end{equation}
\emph{Size of $p_K$.} The coefficients of $T_{2k}$ alternate in sign, so the sum of their absolute values is $|T_{2k}(i)|\le(1+\sqrt2)^{2k}$. For $v=m+Z$, $H_{2j}(m+Z)=\sum_\ell\binom{2j}\ell m^{2j-\ell}H_\ell(Z)$, and $\binom{2j}\ell\ell!\le(2j)^\ell$ gives $\E H_{2j}(v)^2\le(m^2+2j)^{2j}$. Hence for $|m|\le M$ and $j\le K$, $\|M^{1-2j}H_{2j}(v)\|_{L_2}\le M(1+2K/M^2)^j=M(25/24)^j$, and by Minkowski's inequality
\[
\|p_K(v)\|_{L_2}\le M\Big(\tfrac2\pi+\tfrac4\pi\sum_{k=1}^K\tfrac{(1+\sqrt2)^{2k}(25/24)^k}{4k^2-1}\Big)\le M\,e^{1.81K},
\]
using $(1+\sqrt2)^2\cdot\frac{25}{24}<6.08<e^{1.81}$ and $\sum_k\frac1{4k^2-1}<\frac12$. With $M<7\sqrt K\le7e^{0.19K}$ for $K\ge5$,
\begin{equation}\label{e:l2}
\|p_K(v)-|v|\|_{L_2}\le Me^{1.81K}+M+1<8e^{2K}\qquad(|m|\le M).
\end{equation}

\emph{Bias.} Two facts: for $v\sim\cN(m,1)$, $0\le\E|v|-|m|=2\varphi(m)-2|m|\Phi(-|m|)\le e^{-m^2/2}$; and $|\mathrm{clip}_B(x)-x|\le x^2/(4B)$. Let $p_j=\Pr(|u_j|\le A)$, so $\E g(u_j,v_j)=\E|v_j|+p_j\,\E\,\mathrm{clip}_B(p_K(v_j)-|v_j|)$. If $|m_j|\le M$,
\[
\E g-|m_j|=(1-p_j)(\E|v_j|-|m_j|)+p_j(P(m_j)-|m_j|)+p_j\big(\E\,\mathrm{clip}_B(X_j)-\E X_j\big),
\]
where $X_j=p_K(v_j)-|v_j|$.
The first term is at most $e^{-A^2/8}=e^{-1.5K}$: if $|m_j|\le A/2$ then $1-p_j\le2\Phi(-A/2)\le e^{-A^2/8}$ and $\E|v_j|-|m_j|<1$, and otherwise $\E|v_j|-|m_j|\le e^{-A^2/8}$. The second is at most $2.21/\sqrt K$ by \eqref{e:approx}, and the third at most $64e^{4K}/(4B)=\frac14e^{-0.5K}$ by \eqref{e:l2}. If $|m_j|>M=2A$, then $p_j\le\Phi(-A)\le e^{-6K}$, so $|\E g-|m_j||\le e^{-m_j^2/2}+p_jB\le65e^{-1.5K}$. Since $\sqrt K(\frac14e^{-0.5K}+65e^{-1.5K})<0.13$ for $K\ge5$,
\[
\big|\E\,g(u_j,v_j)-|m_j|\big|\le\frac{2.34}{\sqrt K}\qquad\text{for every }m_j\in\R .
\]
\emph{Variance.} If $|m_j|\le M$, $\mathrm{Var}(D_j)\le\E X_j^2\le64e^{4K}$ by \eqref{e:l2}; otherwise $\mathrm{Var}(D_j)\le B^2p_j\le4096e^{3K}<64e^{4K}$. So $\mathrm{Var}(D_j)\le s^2:=64e^{4K}$, and $|D_j-\E D_j|\le2B$.

\emph{Concentration.} Write $\frac1d\sum_jg-\E\frac1d\sum_jg=\frac1d\sum_j(|v_j|-\E|v_j|)+\frac1d\sum_j(D_j-\E D_j)$. The first map is $d^{-1/2}$-Lipschitz in $v$, so it exceeds $\sqrt{2L/d}=\sqrt{2/N}$ in absolute value with probability at most $2e^{-L}=\delta/2$. By Bernstein's inequality \citep[Theorem~2.10]{blm}, the second exceeds $t$ with probability at most $2\exp\big(-dt^2/(2(s^2+\frac23Bt))\big)$; for $t=\sqrt{2s^2/N}+\frac{4B}{3N}$ one has $dt^2\ge2L(s^2+\frac23Bt)$, so this is at most $\delta/2$. Since $K\le\frac15\log N$, $e^{2K}\le N^{2/5}$ and $e^{4.5K}\le N^{9/10}$, so $t\le(8\sqrt2+\frac{256}3)N^{-1/10}<97N^{-1/10}$. For $\log N\ge25$, $\sqrt{\log N/5}\;N^{-1/10}\le\sqrt5\,e^{-2.5}$, which gives $t<18/\sqrt K$, and $\sqrt{2/N}<0.001/\sqrt K$.

\emph{Conclusion.} With probability at least $1-\delta$, $|\frac1d\sum_jg-\bar\Psi|<20.4/\sqrt K$. Since $\log N\ge25$, $K\ge\frac4{25}\log N$, so $|\hat h/(\sigma\sqrt d)-\Psi(\mu)|<\sqrt2\cdot20.4\cdot\frac52/\sqrt{\log N}<78/\sqrt{\log N}$. As $\log(e+N)<1.01\log N$, it suffices that $\tau=\eps\sqrt T/d\ge78/\sqrt{\log N}$, which holds for the smallest multiple $T$ of $D$ with $T\ge6300\,d^2/(\eps^2\log(e+N))$, and $T<6300\,d^2/(\eps^2\log(e+N))+2d$. \qed

\begin{remark}[Constants]\label{r:upperconst}
The constants are not optimized. The polynomial estimator is used only when $d/\log(4/\delta)\ge e^{25}$; below that the procedure is the plug-in estimator, whose bound $(2d^2+4d\log(1/\delta))/\eps^2$ is the general bound of \cref{p:all}. Numerically, the polynomial estimator's bias stays below $2.34/\sqrt K$ for $K=5,6,7$, with a maximum of about $0.90$, $0.83$, $0.78$ at $m=0$.
\end{remark}

\section{Proof of the projection lemma and of the lower bound for affine images}\label{s:affine}
\paragraph{Proof of \cref{p:invariance}.} (b) Let a learner $\mathcal A$ for $\cX$ be $(\eps,\delta)$-correct with budget $T$. Define a learner for $L^\top\cX$ with parameter $\alpha\in\R^r$: whenever $\mathcal A$ chooses $x$, query $L^\top x$. The observation $\langle L^\top x,\alpha\rangle+Z=\langle x,L\alpha\rangle+Z$ is what $\mathcal A$ sees on $\cX$ under parameter $L\alpha$, so $\mathcal A$'s output is within $\eps$ of $h_\cX(L\alpha)=\max_{x\in\cX}\langle L^\top x,\alpha\rangle=h_{L^\top\cX}(\alpha)$ with probability at least $1-\delta$, for every $\alpha$. (a) Apply (b) with $L=B^\top$ and with $L=(B^{-1})^\top$. For identification, output $B\hat x$.\qed

\paragraph{Proof of the lower bound in \cref{t:affine}.} Let $\cX_0\in\{\cube,\conv(\cube)\}$. By \cref{p:invariance}(a) with $B^{-1}$, $\Tstar(v+B\cX_0)=\Tstar(B^{-1}v+\cX_0)$. Signed permutation matrices map $\cX_0$ onto itself, so by \cref{p:invariance}(a) again we may assume $v_1\ge v_2\ge\dots\ge v_d\ge0$. Let $r=\lfloor d/2\rfloor$. For $i\le r$ put $\gamma_i=v_{2i}/v_{2i-1}$ if $v_{2i-1}>0$ and $\gamma_i=0$ otherwise, so $\gamma_i\in[0,1]$, and let $L\in\R^{d\times r}$ have columns $\ell_i=\gamma_ie_{2i-1}-e_{2i}$. Then $L^\top v=0$, so $L^\top(v+x)=L^\top x$, and for $x\in\conv(\cube)$
\[
(L^\top x)_i=\gamma_ix_{2i-1}-x_{2i}\in[-w_i,w_i],\qquad w_i=\frac{1+\gamma_i}{\sqrt d}\in\Big[\frac1{\sqrt d},\frac2{\sqrt d}\Big].
\]
Taking $x_{2i-1}=s_i/\sqrt d$ and $x_{2i}=-s_i/\sqrt d$ for any signs $s\in\{\pm1\}^r$ attains every vertex $(s_iw_i)_i$ of the box $\prod_i[-w_i,w_i]$, so $\conv(L^\top(v+\cX_0))$ is that box, which equals $W\conv(\cX_r)$ with $W=\mathrm{diag}(w_i\sqrt r)$ invertible. By \cref{p:invariance}(b), the remark in \cref{s:setting} on convex hulls, \cref{p:invariance}(a) and \cref{t:main}(a) in dimension $r$,
\[
\Tstar(v+\cX_0)\ge\Tstar(L^\top(v+\cX_0))\ge\Tstar(W\conv(\cX_r))=\Tstar(\conv(\cX_r))\ge c'\frac{r^2}{\eps^2\log r}
\]
for any $c'<c^\star$ and $r\ge d_0(\delta,c')$. Since $r\ge(d-1)/2$, this exceeds $c\,d^2/(\eps^2\log d)$ for any $c<c'/4$ and large $d$; because $d_0$ in \cref{t:main}(a) is uniform over $\delta\le1/4$, so is $d_2$.

Finally, $\{0,1\}^d=\tfrac12\mathbf 1+\tfrac{\sqrt d}2\cube$ because every coordinate of $\tfrac12\mathbf 1+\tfrac{\sqrt d}2x$ with $x\in\cube$ is $\tfrac12\pm\tfrac12$. The upper bound is proved in \cref{s:extensions}.\qed

\section{Proofs for affine images (upper bound) and general action sets}\label{s:extensions}
\subsection{Proof of the upper bound in \texorpdfstring{\cref{t:affine}}{the affine-images theorem}}
\begin{proof}
It suffices to treat $v'+\cube$ with $v'=B^{-1}v$, since adding the interior of the convex hull only adds actions. Because $\cube=-\cube$, both $v'+x$ and $v'-x$ are actions for every $x\in\cube$. Querying the pair gives $Y^\pm=\langle v',\theta\rangle\pm\langle x,\theta\rangle+Z^\pm$, and $(Y^+-Y^-)/2$ and $(Y^++Y^-)/2$ are independent with laws $\cN(\langle x,\theta\rangle,1/2)$ and $\cN(\langle v',\theta\rangle,1/2)$. Run the procedure of \cref{t:main}(b) at accuracy $\eps/2$ and confidence $\delta/2$, replacing each query $x$ by such a pair and using the half-difference plus independent $\cN(0,1/2)$ noise, which has the law of a direct query. Average the half-sums of $n=\lceil4\log(4/\delta)/\eps^2\rceil$ pairs to estimate $\langle v',\theta\rangle$ within $\eps/2$ with probability $1-\delta/2$. The sum of the two estimates is within $\eps$ of $h_{v'+\cube}(\theta)=\langle v',\theta\rangle+\|\theta\|_1/\sqrt d$ with probability $1-\delta$, using at most twice the budget of \cref{t:main}(b) plus $2n$ queries. Since $d/\log(8/\delta)\ge N/2$ and $\log(e+N/2)\ge\frac12\log(e+N)$, this gives the stated bound. The lower bound is proved in \cref{s:affine}.
\end{proof}

\subsection{Proof of \texorpdfstring{\cref{p:all}}{the bounds for every action set}}
\begin{proof}
By the Kiefer--Wolfowitz theorem \citep{kw}, \citep[Theorem~21.1]{lattimore} there is a probability measure $\pi$ on $\cX$ with at most $d(d+1)/2$ support points such that $V=\sum_x\pi(x)xx^\top$ is invertible and $x^\top V^{-1}x\le d$ for all $x\in\cX$. Since $\sum_x\pi(x)\,x^\top V^{-1}x=\mathrm{tr}(I_d)=d$, equality holds on the support of $\pi$.

\emph{Lower bound.} Fix a learner with budget $T$ and let $M=\E_0\big[\sum_{t\le T}x_tx_t^\top\big]$ under $\theta=0$. Then
\[
\sum_x\pi(x)\,x^\top V^{-1}MV^{-1}x=\mathrm{tr}(V^{-1}M)=\E_0\sum_{t\le T}x_t^\top V^{-1}x_t\le dT,
\]
so some $x^\ast$ in the support of $\pi$ has $x^{\ast\top}V^{-1}MV^{-1}x^\ast\le dT$. For $\eta>0$ let $\theta^\ast=\lambda V^{-1}x^\ast$ with $\lambda=2(1+\eta)\eps/d$. By Cauchy--Schwarz in the $V^{-1}$ inner product, $h_\cX(\theta^\ast)=\lambda\max_xx^\top V^{-1}x^\ast=\lambda d=2(1+\eta)\eps$, while $h_\cX(0)=0$. By the divergence decomposition \citep[Lemma~15.1]{lattimore},
\[
\KL(\Pr_0\,\|\,\Pr_{\theta^\ast})=\tfrac12\E_0\sum_{t\le T}\langle x_t,\theta^\ast\rangle^2=\tfrac{\lambda^2}2\,x^{\ast\top}V^{-1}MV^{-1}x^\ast\le\frac{2(1+\eta)^2\eps^2T}{d}.
\]
If the learner is $(\eps,\delta)$-correct, the event $\{\hat h>(1+\eta)\eps\}$ has probability at most $\delta$ under $\Pr_0$ and at least $1-\delta$ under $\Pr_{\theta^\ast}$, so the data-processing inequality gives $\KL(\Pr_0\|\Pr_{\theta^\ast})\ge\kl(\delta,1-\delta)$. Let $\eta\to0$. The inequality $\kl(\delta,1-\delta)\ge\log(1/(2.4\delta))$ is from \citet{kaufmann}.

\emph{Upper bound.} Let $T_1=\lceil(2d^2+4d\log(1/\delta))/\eps^2\rceil$ and query each support point $x$ of $\pi$ exactly $\lceil T_1\pi(x)\rceil$ times, at most $T_1+d(d+1)/2$ queries in total. The information matrix $A=\sum_t x_tx_t^\top$ satisfies $A\succeq T_1V$, so least squares gives $\hat\theta=\theta+A^{-1/2}g$ in law with $g\sim\cN(0,I_d)$. Output $\hat h=h_\cX(\hat\theta)$. Then
\[
|\hat h-h_\cX(\theta)|\le\max_{x\in\cX}|\langle A^{-1/2}x,g\rangle|\le\max_{x\in\cX}\sqrt{x^\top A^{-1}x}\,\|g\|_2\le\sqrt{d/T_1}\,\|g\|_2 .
\]
By Gaussian concentration for the $1$-Lipschitz function $\|g\|_2$ and $\E\|g\|_2\le\sqrt d$ \citep{blm}, $\|g\|_2\le\sqrt d+\sqrt{2\log(1/\delta)}$ with probability at least $1-\delta$, and then $|\hat h-h_\cX(\theta)|^2\le d(2d+4\log(1/\delta))/T_1\le\eps^2$.

\emph{Attainment.} Every centered ellipsoid is $B$ times the unit ball, which has $\Tstar=O(d\log(2/\delta)/\eps^2)$ for $\eps\le1$ by \citet[Theorem~8]{mxj} or \cref{p:blocks}(b) with $m=1$; apply \cref{p:invariance}(a). For affine cubes use \cref{t:affine}.
\end{proof}

\subsection{Proof of \texorpdfstring{\cref{p:valid}}{valuation versus identification}}
\begin{proof}
Run an identification learner with accuracy $\eps/2$ and confidence $\delta_1$ to obtain $\hat x$ with $\langle\hat x,\theta\rangle\in[h_\cX(\theta)-\eps/2,\,h_\cX(\theta)]$. Query $\hat x$ another $n=\lceil8\log(2/\delta_2)/\eps^2\rceil$ times and output the average $\bar Y\sim\cN(\langle\hat x,\theta\rangle,1/n)$, which is within $\eps/2$ of $\langle\hat x,\theta\rangle$ with probability at least $1-2e^{-n\eps^2/8}\ge1-\delta_2$. Then $|\bar Y-h_\cX(\theta)|\le\eps$ with probability at least $1-\delta_1-\delta_2$.
\end{proof}

\subsection{Proof of \texorpdfstring{\cref{t:table}}{the three-set comparison}}
\begin{proof}
\emph{Cross-polytope vertices.} These are $2d$ arms with means $\pm\theta_j$. Median elimination identifies an $\eps$-optimal arm with $O(d\log(1/\delta)/\eps^2)$ samples \citep{evendar}; its analysis for bounded rewards applies to Gaussian rewards through sub-Gaussian tail bounds, so by \cref{p:valid} valuation costs $O(d/\eps^2)$ at fixed $\delta$. \Cref{p:all} gives $\Omega(d/\eps^2)$ for valuation. For identification at a fixed $\delta'\in(0,1/2)$, apply \cref{p:valid} with $\delta_1=\delta'$ and $\delta_2=(1/2-\delta')/2$: $\Tstar_{\mathrm{id}}(\cX,\eps/2,\delta')\ge d\,\kl(\delta,1-\delta)/(2\eps^2)-8\log(2/\delta_2)/\eps^2-1$ with $\delta=\delta'+\delta_2<1/2$, which is $\Omega(d/\eps^2)$ for large $d$; replacing $\eps$ by $2\eps$ gives $\Tstar_{\mathrm{id}}(\cX,\eps,\delta')=\Omega(d/\eps^2)$.
\emph{Identification at every fixed $\delta<1/2$.} \citet[Table~1]{mxj} give $\Omega(d^2/\eps^2)$ for identification on the ball and on $\{-1,1\}^d$ at a small fixed failure probability $\delta_0$; amplification extends this to every fixed $\delta\in(0,1/2)$. Given an $(\eps,\delta)$-correct identifier, run $k=\lceil\log(2/\delta_0)/\log(1/\delta)\rceil$ independent copies, query each returned action $n=\lceil8\log(4k/\delta_0)/\eps^2\rceil$ times, and output the one with the largest average. With probability at least $1-\delta^k\ge1-\delta_0/2$ some copy returns an $\eps$-optimal action, and with probability at least $1-\delta_0/2$ every average is within $\eps/2$ of its mean, so the output is $2\eps$-optimal with probability at least $1-\delta_0$. Hence $\Tstar_{\mathrm{id}}(\cX,2\eps,\delta_0)\le k\,\Tstar_{\mathrm{id}}(\cX,\eps,\delta)+kn$; since $k$ and $\eps^2n$ do not depend on $d$, the $\Omega(d^2/\eps^2)$ bound holds at every fixed $\delta<1/2$.

\emph{Ball.} Identification is $\Theta(d^2/\eps^2)$ at fixed $\delta$ by \citet[Table~1]{mxj} and the amplification above; valuation is $O(d/\eps^2)$ by \citet[Theorem~8]{mxj} or \cref{p:blocks}(b) with $m=1$, and $\Omega(d/\eps^2)$ by \cref{p:all}.
\emph{Cube vertices.} Identification is $\Theta(d^2/\eps^2)$ at fixed $\delta$ by \citet[Table~1]{mxj} for $\{-1,1\}^d$, the amplification above and \cref{p:invariance}(a); valuation is \cref{t:main}.
\end{proof}

\section{Upper bounds and constants for the ball}\label{s:ballproofs}
Write $r=\|\theta\|_2$ and $\eta=\eps/32$. For $s\in\{\pm1\}^d$ the query $s/\sqrt d$ has unit norm. If it is repeated $n$ times with average $\bar Y$, then $W=\sqrt d\,\bar Y=s^\top\theta+\sqrt v\,Z$ with $v=d/n$, and for uniformly random $s$, $\E W^2=r^2+v$ and $\mathrm{Var}(W^2)=2r^4-2\sum_j\theta_j^4+4vr^2+2v^2\le2(r^2+v)^2$. We use: if $\E Q=r^2$, $\mathrm{Var}(Q)=V$ and $\hat r=\sqrt{Q_+}$, then $\E(\hat r-r)^2\le\min\{\sqrt V,V/r^2\}$, since $|\sqrt{a_+}-b|^2\le|a-b^2|$ and, for $b>0$, $\le(a-b^2)^2/b^2$.

\paragraph{The randomized design.} All of the following is fixed before any observation and uses independent randomness. \emph{Pilot:} $M=200$ random sign directions, each queried $n_0=\lceil d/\eta^2\rceil$ times; $U_0^2$ is the average of their $W^2$, and $v=d/n_0\in[\eta^2/2,\eta^2]$. By Chebyshev's inequality the event $G=\{\frac12(r^2+v)\le U_0^2\le\frac32(r^2+v)\}$ has $\Pr(G^c)\le8/M=1/25$. With $a=r^2/\eta^2$ and $q=U_0^2/\eta^2$, on $G$ we have $a/2+1/4\le q\le\frac32(a+1)$. \emph{Sign banks:} with $J=\lceil\log_2d\rceil$ and $D=2^J$, for each $m=2^j$, $j<J$, take $m$ random sign directions, each queried $n_m=\lceil d/(m\eta^2)\rceil$ times, and let $Q_m$ be the average of $W_i^2-d/n_m$. Then $\E Q_m=r^2$ and $\mathrm{Var}(Q_m)\le2r^4/m+4\eta^2r^2+2m\eta^4$. \emph{Full bank:} query each row of $H/\sqrt d$, where $H$ is formed by the first $d$ columns of a $D\times D$ Sylvester--Hadamard matrix, $n_F=\lceil d/(D\eta^2)\rceil$ times; least squares gives $\hat\theta\sim\cN(\theta,\sigma^2I_d)$ with $\sigma^2\le\eta^2$, and $Q_F=\|\hat\theta\|_2^2-d\sigma^2$ has $\E Q_F=r^2$ and $\mathrm{Var}(Q_F)=4\sigma^2r^2+2d\sigma^4$.

\emph{Selection.} After all observations are in, report $\sqrt{(Q_m)_+}$ for the smallest bank size $m\ge\max\{1,q\}$, or $\sqrt{(Q_F)_+}$ if there is none. Conditioning on the pilot leaves the banks' laws unchanged. On $G$, a selected sign bank has $a/2\le m<3(a+1)$, so $\mathrm{Var}(Q_m)\le14\eta^2r^2+6\eta^4$; if the full bank is selected then $q>D/2\ge d/2$, so $d<3(a+1)$ and $\mathrm{Var}(Q_F)<10\eta^2r^2+6\eta^4$. Splitting at $r=\eta$, the square-root bound gives conditional mean squared error at most $20\eta^2$ for every pilot outcome in $G$, and Markov's inequality gives $\Pr(|\hat r-r|>\eps)\le1/25+20/1024=381/6400<1/10$. Every query is charged, selected or not, and the budget is at most $(201+J)d/\eta^2+200+2D-1\le1025(201+J)\,d/\eps^2$.

\emph{Known radius.} If $\|\theta\|_2\le R$, prepare only the sign banks with $m\le2^{J_R}$, where $J_R=\min\{J,\lceil\log_2(\frac32(1+R^2/\eta^2))\rceil\}$, and the full bank only if $J_R=J$. If $J_R<J$ and no prepared bank satisfies the selection rule, output $0$; on $G$ this cannot happen, since $q\le\frac32(1+R^2/\eta^2)\le2^{J_R}$, so the requested scale is available, so the same analysis gives budget at most $1025(201+J_R)\,d/\eps^2$, which is $O(d[1+\log\min\{d,(R/\eps)^2\}]/\eps^2)$ for $R\ge6\eps$. Querying the pilot first and then only the selected bank is adaptive and costs at most $200\lceil d/\eta^2\rceil+D\lceil d/(D\eta^2)\rceil\le206{,}025\,d/\eps^2$, since every bank size divides $D$.

\paragraph{The deterministic design.} Query the rows of $H/\sqrt d$ a total of $N_D=D\lceil60d^{3/2}/(D\eps^2)\rceil\le62d^{3/2}/\eps^2$ times, so that $\sigma^2\le\eps^2/(60\sqrt d)$, and report $\sqrt{(\|\hat\theta\|_2^2-d\sigma^2)_+}$. If $r^2\ge\sigma^2\sqrt d$ the second square-root bound gives at most $4\sigma^2+2\sigma^2\sqrt d$, and otherwise the first gives at most $\sigma^2\sqrt{4\sqrt d+2d}$; both are at most $6\sigma^2\sqrt d\le\eps^2/10$, and Markov's inequality gives confidence $1/10$.

\paragraph{Smaller $\delta$ and constants.} For $\delta<1/10$, the median of $\lceil4\log(1/\delta)\rceil$ independent copies of any of the three procedures stays in its class (fixed in advance, deterministic, or adaptive without private randomness) and fails with probability at most $\delta$ by Hoeffding's inequality, since each copy fails with probability at most $1/10$. At $\delta=1/10$, $q_\delta=59/80$ and the bounds read
\begin{gather*}
\tfrac{59}{1280}\,\tfrac{d^{3/2}}{\eps^2}\le T_{\mathrm{det}}\le62\,\tfrac{d^{3/2}}{\eps^2},\qquad
\tfrac{3481}{25600}\,\tfrac d{\eps^2}\le T_{\mathrm{ada}}\le52\,\tfrac d{\eps^2},\\
\max\Big\{\tfrac{3481}{25600}\,\tfrac d{\eps^2},\tfrac{dL_\infty}{2048\eps^2}\Big\}\le T_{\mathrm{ran}}\le1025(201+J)\,\tfrac d{\eps^2},
\end{gather*}
where the adaptive upper bound comes from a two-stage estimator of the kind used for \cref{p:blocks}(b): with $T_0=50d/\eps^2$, query each coordinate $\lceil T_0/(2d)\rceil$ times to get $\hat\theta$, then query $\hat\theta/\|\hat\theta\|_2$ (or $e_1$ if $\hat\theta=0$) a total of $\lceil T_0/2\rceil$ times with average $z$; $Q=\|\hat\theta\|_2z$ has $\E Q=r^2$ and $\mathrm{Var}(Q)\le4s^2r^2+4s^4$ with $s^2=d/T_0$, so $\sqrt{Q_+}$ has mean squared error at most $5s^2=\eps^2/10$. These constants are conservative.

\paragraph{The logarithmic form of (c).} Let $a=R/\eps\ge6$ and $M_R=\min\{d,a^2\}$. Since $a-5\ge a/6$, $\min\{d/800,(a-5)^2\}\ge M_R/800$, so $L_R\ge\max\{1,\log_2(M_R/800)\}$. The two expressions $1$ and $\log_2(M_R/800)$ bound $(1+\log M_R)/(1+\log1600)$ from above for $M_R\le1600$ and $M_R>1600$ respectively, since they agree with it at $M_R=1600$ and $1/\log2>1/(1+\log1600)$.

\section{Products of balls and \texorpdfstring{$\ell_q$}{lq} balls}\label{s:blockproofs}
For $d=mk$ write $\theta=(\theta^{(1)},\dots,\theta^{(m)})$ with $\theta^{(j)}\in\R^k$, and let
\[
\cX_{m,k}=\big\{x=(x^{(1)},\dots,x^{(m)}):\ \|x^{(j)}\|_2\le1/\sqrt m\ \text{for every }j\big\},
\]
whose value is $h_{\cX_{m,k}}(\theta)=m^{-1/2}\sum_{j=1}^m\|\theta^{(j)}\|_2$.
For $m=1$ this is the unit ball and for $m=d$ the cube $\conv(\cube)$.
\begin{proposition}[Products of balls]\label{p:blocks}
\begin{enumerate}[label=(\alph*)]
\item For every $\delta\in(0,1/2)$ and $c<c^\star$ there is $m_0(\delta,c)$ such that for all $m\ge m_0$, $k\ge1$ and $\eps>0$,
\[
\Tstar(\cX_{m,k},\eps,\delta)\;\ge\;\max\Big\{c\,\frac{m^2}{\eps^2\log m},\ \frac{d\,\kl(\delta,1-\delta)}{2\eps^2}\Big\}.
\]
\item For all $m,k\ge1$, $\eps>0$ and $\delta\in(0,1/2)$,
\[
\Tstar(\cX_{m,k},\eps,\delta)\;\le\;\Big(\frac{160\,md}{\eps^2}+32\,d\Big)\log(2/\delta).
\]
\end{enumerate}
In particular, with $m=d^a$ for $a\in(1/2,1)$, at fixed $\delta$ and $\eps\le1$ the cost lies between order $d^{2a}/(\eps^2\log d)$ and $d^{1+a}/\eps^2$, strictly between the ball's $d/\eps^2$ and the cube's $d^2/(\eps^2\log d)$. For $m=1$ and $\eps\le1$, part (b) is a self-contained $O(d\log(2/\delta)/\eps^2)$ upper bound for the ball.
\end{proposition}
\paragraph{Relation to the separation of \citet{mxj}.} The screening algorithm behind their separation \citep[Theorem~7]{mxj}, described in \cref{s:intro}, works on a union of orthogonal unit balls. The value of such a union is the largest of the block norms, each cheap to estimate, whereas the value of the product $\cX_{m,k}$ is their sum, which \cref{p:blocks} shows is expensive. With cubes of dimension $d'$ in place of balls, \cref{t:main,t:table} show that, at fixed confidence and for large $d'$, estimating the value of each cube costs within a factor of order $\log d'$ of identification on that cube.

\begin{proposition}[$\ell_q$ balls]\label{p:lq}
Let $q\in(2,\infty)$, $r=q/(q-1)\in(1,2)$ and $\mathcal B_q^d=\{x\in\R^d:\|x\|_q\le1\}$, so that $h_{\mathcal B_q^d}(\theta)=\|\theta\|_r$. Let $\mathcal E_{k,r}$ be the error of best uniform approximation of $|u|^r$ on $[-1,1]$ by polynomials of degree at most $k$, let $\beta_r=\lim_{k\to\infty}k^r\mathcal E_{k,r}>0$ \citep{bernstein38}, and let $c_r^\star=\beta_r^2(\log2)^{2r-1}/(16e\,r^2)$. For every $\delta\in(0,1/2)$ and $c<c_r^\star$ there is $d_0(\delta,c,q)$, uniform over $\delta\le1/4$, such that for all $d\ge d_0$ and $\eps>0$,
\[
\Tstar(\mathcal B_q^d,\eps,\delta)\;\ge\;c\,\frac{d^{2-2/q}}{\eps^2(\log d)^{2r-1}}.
\]
\end{proposition}
Since $2-2/q>1$, every $\ell_q$ ball with $2<q<\infty$ needs superlinearly many samples; among the $\ell_q$ balls with $q\ge2$, only the Euclidean ball has linear cost. As $q\to\infty$ the bound tends to that of \cref{t:main}(a). Numerically, $\beta_{1.5}\approx0.178$ and $\beta_{1.25}\approx0.236$.

\subsection{Proof of \texorpdfstring{\cref{p:blocks}}{products of balls}}
\begin{proof}
(a) Let $L:\R^m\to\R^d$ map $\alpha$ to the vector whose $j$-th block is $\alpha_je_1$. Then $L^\top x=(x^{(1)}_1,\dots,x^{(m)}_1)$, and as $x$ ranges over $\cX_{m,k}$ the first coordinates of the blocks range independently over $[-1/\sqrt m,1/\sqrt m]$, so $L^\top\cX_{m,k}=\conv(\cX_m)$. By \cref{p:invariance}(b) and \cref{t:main}(a) in dimension $m$, $\Tstar(\cX_{m,k})\ge\Tstar(\conv(\cX_m))\ge c\,m^2/(\eps^2\log m)$. The second term is \cref{p:all}.

(b) Let $D_m$ be the smallest power of two with $D_m\ge m$, so $D_m<2m$, and let $H\in\{\pm1\}^{D_m\times D_m}$ be a Sylvester--Hadamard matrix; we use its first $m$ columns. Put $T_0=20md/\eps^2$, $n_1=\lceil T_0/(2kD_m)\rceil$, $n_2=\lceil T_0/(2D_m)\rceil$ and $s^2=d/T_0$. One run has two stages.

\emph{Stage 1.} For $a\le D_m$ and $\ell\le k$, the action $x^{(a,\ell)}$ has $j$-th block $(H_{aj}/\sqrt m)e_\ell$, so it lies in $\cX_{m,k}$. Query each $n_1$ times, let $\bar Y_{a\ell}$ be the average and set $\hat\theta^{(j)}_\ell=(\sqrt m/D_m)\sum_aH_{aj}\bar Y_{a\ell}$. Since $H^\top H=D_mI$, the vectors $\hat\theta^{(j)}$ are independent with $\hat\theta^{(j)}\sim\cN(\theta^{(j)},\sigma_1^2I_k)$ and $\sigma_1^2=m/(D_mn_1)\le2d/T_0$.

\emph{Stage 2.} Let $\hat u^{(j)}=\hat\theta^{(j)}/\|\hat\theta^{(j)}\|_2$, or a fixed unit vector if $\hat\theta^{(j)}=0$. The action $\tilde x^{(a)}$ has $j$-th block $(H_{aj}/\sqrt m)\hat u^{(j)}$. Query each $n_2$ times, let $\tilde Y_a$ be the average and set $z_j=(\sqrt m/D_m)\sum_aH_{aj}\tilde Y_a$. Conditionally on Stage 1, the $z_j$ are independent with $z_j\sim\cN(\langle\hat u^{(j)},\theta^{(j)}\rangle,\sigma_2^2)$ and $\sigma_2^2=m/(D_mn_2)\le2m/T_0$.

\emph{Estimator.} Let $\hat Q_j=\|\hat\theta^{(j)}\|_2z_j$, $\hat r_j=\sqrt{(\hat Q_j)_+}$ and $\hat h=m^{-1/2}\sum_j\hat r_j$, and write $r_j=\|\theta^{(j)}\|_2$. Since $\E[\hat Q_j\mid\hat\theta^{(j)}]=\langle\hat\theta^{(j)},\theta^{(j)}\rangle$, we have $\E\hat Q_j=r_j^2$ and, by the law of total variance,
\[
\mathrm{Var}(\hat Q_j)=\sigma_2^2\,\E\|\hat\theta^{(j)}\|_2^2+\mathrm{Var}\langle\hat\theta^{(j)},\theta^{(j)}\rangle=(\sigma_1^2+\sigma_2^2)r_j^2+k\sigma_1^2\sigma_2^2\le4s^2r_j^2+4s^4,
\]
because $\sigma_1^2+\sigma_2^2\le2(d+m)/T_0\le4s^2$ and $k\sigma_1^2\sigma_2^2\le4kdm/T_0^2=4s^4$. For $a\in\R$ and $b\ge0$, $|\sqrt{a_+}-\sqrt b|^2\le\min\{|a-b|,(a-b)^2/b\}$. If $r_j\le2s$, then $\E(\hat r_j-r_j)^2\le\E|\hat Q_j-r_j^2|\le\sqrt{20}\,s^2<5s^2$; if $r_j>2s$, then $\E(\hat r_j-r_j)^2\le\mathrm{Var}(\hat Q_j)/r_j^2\le5s^2$. By Cauchy--Schwarz, $\E(\hat h-h_{\cX_{m,k}}(\theta))^2\le\sum_j\E(\hat r_j-r_j)^2\le5ms^2=\eps^2/4$, so a run errs by more than $\eps$ with probability at most $1/4$.

\emph{Boosting.} The median of $K=\lceil8\log(1/\delta)\rceil$ independent runs errs only if at least half of them do, which has probability at most $e^{-K/8}\le\delta$. A run uses $kD_mn_1+D_mn_2<T_0+(k+1)D_m\le T_0+4d$ queries, and $K<8\log(2/\delta)$.
\end{proof}

\subsection{Proof of \texorpdfstring{\cref{p:lq}}{lq balls}}
\begin{proof}
Let $\tilde{\mathcal B}=d^{-1/2}\mathcal B_q^d$; by \cref{p:invariance}(a), $\Tstar(\mathcal B_q^d)=\Tstar(\tilde{\mathcal B})$, and $h_{\tilde{\mathcal B}}(\theta)=d^{-1/2}\|\theta\|_r$. Every $x\in\tilde{\mathcal B}$ has $|x_j|\le\|x\|_q\le d^{-1/2}$, so $\tilde{\mathcal B}\subset\conv(\cube)$, and \cref{l:sim,l:hybrid} apply to learners on $\tilde{\mathcal B}$ with $\sigma^2=d/T$.

\emph{Priors.} Fix an even $k$ and $m=k+1$. By duality for best uniform approximation (Hahn--Banach and the Riesz representation theorem; compare \citealp[Lemma~6]{cct}), there is a signed measure $\mu$ on $[-1,1]$ of total variation $1$ that annihilates polynomials of degree at most $k$ and has $\int|u|^r\,d\mu=\mathcal E_{k,r}$. Its symmetrization has the same properties, because $|u|^r$ is even, the polynomials of degree at most $k$ are closed under $u\mapsto-u$, and by duality the total variation cannot fall below $1$. Since $\mu$ annihilates constants, $\mu_+$ and $\mu_-$ each have mass $1/2$, so $\nu_1=2\mu_+$ and $\nu_0=2\mu_-$ are symmetric probability measures on $[-1,1]$ with equal moments through order $k$ and $\int|u|^r\,d(\nu_1-\nu_0)=2\mathcal E_{k,r}$. This is the argument of \citet[Lemma~1]{cailow} with $|u|$ replaced by $|u|^r$. With $M=\sqrt m/(2\sqrt e)$ and $P_b$ the law of $\sigma MV$, $V\sim\nu_b$, the proof of \cref{t:main}(a) gives $\TV(Q_0,Q_1)\le d\,2^{-m}$.

\emph{Separation.} Under $P_b^{\otimes d}$, $h=\sigma M\,d^{1/r-1/2}(S/d)^{1/r}$ with $S=\sum_j|V_j|^r$, where the $|V_j|^r\in[0,1]$ are independent with mean $\mu_b$ and $\mu_1-\mu_0=2\mathcal E_{k,r}$. By Hoeffding's inequality, $|S/d-\mu_b|\ge\mathcal E_{k,r}/2$ with probability at most $\eta=2\exp(-d\mathcal E_{k,r}^2/2)$. Put $a_0=\mu_0+\mathcal E_{k,r}/2$ and $a_1=\mu_1-\mathcal E_{k,r}/2$, so $0<a_0<a_1\le1$ and $a_1-a_0=\mathcal E_{k,r}$. Since $t\mapsto t^{1/r}$ is concave with derivative at least $1/r$ on $(0,1]$, $a_1^{1/r}-a_0^{1/r}\ge\mathcal E_{k,r}/r$. With $h_b=\sigma M\,d^{1/r-1/2}a_b^{1/r}$, we have $h<h_0$ under $P_0^{\otimes d}$ and $h>h_1$ under $P_1^{\otimes d}$, each except with probability $\eta$, and $h_1-h_0\ge\sigma M\,d^{1/r-1/2}\mathcal E_{k,r}/r=:\Delta_r$.

\emph{Testing.} If a learner is $(\eps,\delta)$-correct with $\eps<\Delta_r/2$, the test that rejects $P_0$ when $\hat h>(h_0+h_1)/2$ has error probabilities summing to at most $2\delta+2\eta$, so $2\delta+2\eta\ge1-d\,2^{-m}$. Choose $\tau$ and $k$ as in \cref{s:sharp}; then $k=\log_2d+O_\delta(1)$, $\mathcal E_{k,r}=(1+o(1))\beta_r/k^r$ and $d\mathcal E_{k,r}^2\to\infty$, a contradiction for large $d$. Hence no correct learner exists when
\[
T<\frac{M^2d^{2/r}\mathcal E_{k,r}^2}{4r^2\eps^2}=\frac{m\,\mathcal E_{k,r}^2}{16e\,r^2}\cdot\frac{d^{2/r}}{\eps^2}=(1+o(1))\,c_r^\star\,\frac{d^{2-2/q}}{\eps^2(\log d)^{2r-1}},
\]
using $2/r=2-2/q$.
\end{proof}

\section{An explicit superlinear bound}\label{s:elem}
\begin{theorem}[An explicit superlinear bound]\label{t:elem}
For all $d\ge200$, $\eps>0$ and $\delta\le0.1$,
\[
\Tstar(d,\eps,\delta)\;\ge\;\frac{d^{3/2}}{65\,\eps^2}.
\]
\end{theorem}

Fix $T$ and put $\sigma^2=d/T$, $a=r\sigma$ with $r>0$ chosen below. Let $P_0$ put mass $1/2$ at $\pm a$. Let $P_1$ put mass $3/4$ at $0$ and $1/8$ at each of $\pm2a$. Both are symmetric with variance $a^2$, so their moments agree through order three; their fourth moments are $a^4$ and $4a^4$. After dividing by $\sigma$, \eqref{e:taylor} with $m=4$ gives
\[
\TV\big(P_0*\cN(0,\sigma^2),P_1*\cN(0,\sigma^2)\big)\le\frac{5\sqrt{24}}{48}\,r^4 .
\]
Choose $r^4=48/(10\sqrt{24}\,d)$, so that by \cref{l:hybrid} $\TV(Q_0,Q_1)\le1/2$.

Under $P_0^{\otimes d}$ the value is exactly $h=a\sqrt d$. Under $P_1^{\otimes d}$ it is $h=2aB/\sqrt d$ with $B\sim\mathrm{Bin}(d,1/4)$, so $h\le3a\sqrt d/4$ except with probability $e^{-d/32}$, by Hoeffding's inequality. Suppose a learner is $(\eps,\delta)$-correct with budget $T$ and $\eps<a\sqrt d/8$. The test that rejects $P_0$ when $\hat h<7a\sqrt d/8$ errs under $P_0$ only if $|\hat h-h|>\eps$, and under $P_1$ only if $|\hat h-h|>\eps$ or $h>3a\sqrt d/4$. Its two error probabilities sum to at most $2\delta+e^{-d/32}\le0.2+e^{-200/32}<1/2$, contradicting $1-\TV(Q_0,Q_1)\ge1/2$. Hence no such learner exists when
\[
\eps<\frac{a\sqrt d}{8}=\frac{r\,d}{8\sqrt T},\qquad\text{that is, when}\quad T<\frac{r^2d^2}{64\,\eps^2}=\Big(\frac{48}{10\sqrt{24}}\Big)^{1/2}\frac{d^{3/2}}{64\,\eps^2}.
\]
The constant is $0.01546\ldots>1/65$. \qed

Since $\frac{d}{du}(H_3\varphi)=-H_4\varphi$ and $H_4$ has roots $\pm r_1,\pm r_2$ with $r_{1,2}^2=3\mp\sqrt6$, $\|\varphi^{(4)}\|_1=4\big(H_3(r_2)\varphi(r_2)-H_3(r_1)\varphi(r_1)\big)=2.8006\ldots<2.801$; with $2.801$ in place of $\sqrt{24}$ the same argument gives $d^{3/2}/(49\eps^2)$.

\section{Random stopping times}\label{a:stopping}
\begin{remark}[Random stopping times]\label{r:stopping}
Suppose a learner stops at a random time $\tau$ with $\sup_\theta\E_\theta\tau\le n$ and is $(\eps,\delta)$-correct with $\delta<1/2$. Truncating it at $\lceil Kn\rceil$ rounds and outputting $0$ on timeout gives an $(\eps,\delta+1/K)$-correct learner with a fixed budget, by Markov's inequality. Choosing $K$ with $\delta+1/K<1/2$ transfers the lower bounds to expected stopping times, with constants depending on $\delta$.
\end{remark}

\section{Numerical constants}\label{a:constants}
\begin{remark}[Numerical constants]\label{r:constants}
At $\delta=0.1$, evaluating the proof of \cref{t:main}(a) numerically gives a constant of about $10^{-3}$ in front of $d^2/(\eps^2\log d)$ at each dimension from $2\times10^4$ to $10^8$ that we computed (see the table below); at $d=10^5$ the bound is about $9.4\,d/\eps^2$, and at $d=10^6$ about $86\,d/\eps^2$. These values rest on floating-point computations of $\mathcal E_k$ and illustrate the theorem; they are not part of its proof. \Cref{t:elem} gives a fully explicit bound.
\end{remark}

\paragraph{Choice of $k$ in the proof of \cref{t:main}(a).} Choosing $k\approx\log_2d$, the smallest value that keeps $d\,2^{-m}$ bounded, is what gives the factor $\log2$ in $c^\star$; taking $k$ of order $4\log d$ would give $\beta^{\star2}/(64e)\approx4.5\times10^{-4}$. Since $|V_j|\le1$, at the critical budget $\|\theta\|_2\le\sigma M\sqrt d=2\eps/\mathcal E_k$, which is the claim in \cref{r:bounded}.

\paragraph{Values at $\delta=0.1$.}
At $\delta=0.1$, take $\tau=1/8$ and $k$ the smallest even integer with $d\,2^{-(k+1)}\le1/8$. The proof of \cref{t:main}(a) applies when $0.2+2\eta<7/8$, with $\eta=2e^{-d\mathcal E_k^2/2}$. Values of $\mathcal E_k$ come from a linear program on a 6{,}001-point Chebyshev grid. Restricting the maximum to a grid can only lower the approximation error, so these are lower bounds on $\mathcal E_k$ up to solver tolerance; we have not certified them, and the table covers only the listed dimensions.
\begin{center}\small
\begin{tabular}{@{}rrcccc@{}}\toprule
$d$ & $k$ & $k\mathcal E_k$ & valid & lower bound on $\Tstar\,\eps^2\log d/d^2$ & lower bound on $\Tstar\eps^2/d$\\\midrule
$10^4$ & 16 & 0.2795 & no & -- & --\\
$2\times10^4$ & 18 & 0.2796 & yes & $1.04\times10^{-3}$ & 2.1\\
$5\times10^4$ & 18 & 0.2796 & yes & $1.14\times10^{-3}$ & 5.3\\
$10^5$ & 20 & 0.2797 & yes & $1.09\times10^{-3}$ & 9.4\\
$10^6$ & 22 & 0.2798 & yes & $1.18\times10^{-3}$ & 86\\
$10^8$ & 30 & 0.2800 & yes & $1.14\times10^{-3}$ & 6{,}208\\\bottomrule
\end{tabular}
\end{center}
For \cref{t:elem}, $\|\varphi^{(4)}\|_1=\E|H_4(Z)|=2.8006\ldots$ (closed form in \cref{s:elem}), against the bound $\sqrt{24}=4.899$ used in the proof.


\begin{thebibliography}{99}\small
\bibitem[Arias-Castro et~al.(2013)]{acd} E.~Arias-Castro, E.~J.~Cand\`es, M.~A.~Davenport. On the fundamental limits of adaptive sensing. \emph{IEEE Transactions on Information Theory} 59(1):472--481, 2013.
\bibitem[Bernstein(1914)]{bernstein} S.~Bernstein. Sur la meilleure approximation de $|x|$ par des polyn\^omes de degr\'es donn\'es. \emph{Acta Mathematica} 37:1--57, 1914.
\bibitem[Bernstein(1938)]{bernstein38} S.~Bernstein. Sur la meilleure approximation de $|x|^p$ par des polyn\^omes de degr\'es tr\`es \'elev\'es. \emph{Izvestiya Akademii Nauk SSSR, Seriya Matematicheskaya} 2(2):169--190, 1938.
\bibitem[Boucheron et~al.(2013)]{blm} S.~Boucheron, G.~Lugosi, P.~Massart. \emph{Concentration Inequalities: A Nonasymptotic Theory of Independence}. Oxford University Press, 2013.
\bibitem[Cai and Low(2011)]{cailow} T.~T.~Cai, M.~G.~Low. Testing composite hypotheses, Hermite polynomials and optimal estimation of a nonsmooth functional. \emph{The Annals of Statistics} 39(2):1012--1041, 2011.
\bibitem[Castro(2014)]{castro} R.~M.~Castro. Adaptive sensing performance lower bounds for sparse signal detection and support estimation. \emph{Bernoulli} 20(4):2217--2246, 2014.
\bibitem[Chen et~al.(2024)]{chen24} F.~Chen, D.~J.~Foster, Y.~Han, J.~Qian, A.~Rakhlin, Y.~Xu. Assouad, Fano, and Le Cam with interaction: a unifying lower bound framework and characterization for bandit learnability. \emph{NeurIPS}, 2024.
\bibitem[Collier et~al.(2020)]{cct} O.~Collier, L.~Comminges, A.~B.~Tsybakov. On estimation of nonsmooth functionals of sparse normal means. \emph{Bernoulli} 26(3):1989--2020, 2020.
\bibitem[Davenport et~al.(2016)]{davenport} M.~A.~Davenport, A.~K.~Massimino, D.~Needell, T.~Woolf. Constrained adaptive sensing. \emph{IEEE Transactions on Signal Processing} 64(20):5437--5449, 2016.
\bibitem[Degenne et~al.(2020)]{degenne} R.~Degenne, P.~M\'enard, X.~Shang, M.~Valko. Gamification of pure exploration for linear bandits. \emph{ICML}, 2020.
\bibitem[Even-Dar et~al.(2002)]{evendar} E.~Even-Dar, S.~Mannor, Y.~Mansour. PAC bounds for multi-armed bandit and Markov decision processes. \emph{COLT}, 2002.
\bibitem[Fiez et~al.(2019)]{fiez} T.~Fiez, L.~Jain, K.~Jamieson, L.~Ratliff. Sequential experimental design for transductive linear bandits. \emph{NeurIPS}, 2019.
\bibitem[Jiao et~al.(2015)]{jiao} J.~Jiao, K.~Venkat, Y.~Han, T.~Weissman. Minimax estimation of functionals of discrete distributions. \emph{IEEE Transactions on Information Theory} 61(5):2835--2885, 2015.
\bibitem[Kaufmann et~al.(2016)]{kaufmann} E.~Kaufmann, O.~Capp\'e, A.~Garivier. On the complexity of best-arm identification in multi-armed bandit models. \emph{Journal of Machine Learning Research} 17(1):1--42, 2016.
\bibitem[Kiefer and Wolfowitz(1960)]{kw} J.~Kiefer, J.~Wolfowitz. The equivalence of two extremum problems. \emph{Canadian Journal of Mathematics} 12:363--366, 1960.
\bibitem[Kong et~al.(2020)]{kvb} W.~Kong, G.~Valiant, E.~Brunskill. Sublinear optimal policy value estimation in contextual bandits. \emph{AISTATS}, 2020.
\bibitem[Krieg(2026)]{krieg26} D.~Krieg. Randomized versus deterministic optimization for convex and symmetric input classes. arXiv:2611.37642, 2026.
\bibitem[Krieg et~al.(2025)]{knu25} D.~Krieg, E.~Novak, M.~Ullrich. On the power of adaption and randomization. \emph{Forum of Mathematics, Sigma} 13:e152, 2025.
\bibitem[Kunsch et~al.(2024)]{knw24} R.~J.~Kunsch, E.~Novak, M.~Wnuk. Randomized approximation of summable sequences -- adaptive and non-adaptive. \emph{Journal of Approximation Theory} 304:106056, 2024.
\bibitem[Lattimore and Szepesv\'ari(2020)]{lattimore} T.~Lattimore, C.~Szepesv\'ari. \emph{Bandit Algorithms}. Cambridge University Press, 2020.
\bibitem[Lee et~al.(2024)]{lee} J.~N.~Lee, W.~Kong, A.~Pacchiano, V.~Muthukumar, E.~Brunskill. Estimating optimal policy value in linear contextual bandits beyond Gaussianity. \emph{Transactions on Machine Learning Research}, 2024.
\bibitem[Lepski et~al.(1999)]{lns} O.~Lepski, A.~Nemirovski, V.~Spokoiny. On estimation of the $L_r$ norm of a regression function. \emph{Probability Theory and Related Fields} 113:221--253, 1999.
\bibitem[Maiti et~al.(2026)]{mxj} A.~Maiti, Y.~Xu, K.~Jamieson. On the power of adaptivity for $\eps$-best arm identification in linear bandits. \emph{Proceedings of the 39th Conference on Learning Theory}, PMLR 336:4911--4968, 2026. arXiv:2605.15663.
\bibitem[Mannor and Tsitsiklis(2004)]{mannor} S.~Mannor, J.~N.~Tsitsiklis. The sample complexity of exploration in the multi-armed bandit problem. \emph{Journal of Machine Learning Research} 5:623--648, 2004.
\bibitem[Plaskota(1996)]{plaskota} L.~Plaskota. \emph{Noisy Information and Computational Complexity}. Cambridge University Press, 1996.
\bibitem[Price and Woodruff(2013)]{pricewoodruff} E.~Price, D.~P.~Woodruff. Lower bounds for adaptive sparse recovery. \emph{SODA}, 2013.
\bibitem[Soare et~al.(2014)]{soare} M.~Soare, A.~Lazaric, R.~Munos. Best-arm identification in linear bandits. \emph{NeurIPS}, 2014.
\bibitem[Tsybakov(2009)]{tsybakov} A.~B.~Tsybakov. \emph{Introduction to Nonparametric Estimation}. Springer, 2009.
\bibitem[Tu et~al.(2019)]{tbr} S.~Tu, R.~Boczar, B.~Recht. Minimax lower bounds for $\mathcal H_\infty$-norm estimation. \emph{American Control Conference}, 2019.
\bibitem[Varga and Carpenter(1985)]{vargacarpenter} R.~S.~Varga, A.~J.~Carpenter. On the Bernstein conjecture in approximation theory. \emph{Constructive Approximation} 1(1):333--348, 1985.
\bibitem[Wu and Yang(2016)]{wuyang} Y.~Wu, P.~Yang. Minimax rates of entropy estimation on large alphabets via best polynomial approximation. \emph{IEEE Transactions on Information Theory} 62(6):3702--3720, 2016.
\end{thebibliography}
\end{document}